\documentclass[10pt,twocolumn,letterpaper]{article}
\PassOptionsToPackage{table,dvipsnames}{xcolor}

\usepackage[pagenumbers]{cvpr} % To force page numbers, e.g. for an arXiv version

\usepackage{microtype}

\usepackage{tikz}
\usepackage{fontawesome5}

\usetikzlibrary{positioning,arrows.meta,calc,fit,backgrounds,shapes.geometric,decorations.pathreplacing}
\definecolor{qorange}{RGB}{223,109,20}
\definecolor{qorangeL}{RGB}{250,220,188}
\definecolor{vblue}{RGB}{45,110,180}
\definecolor{vblueL}{RGB}{201,223,244}
\definecolor{fgray}{RGB}{140,140,140}
\definecolor{fgrayL}{RGB}{228,228,228}
\definecolor{ogreen}{RGB}{34,160,90}
\definecolor{ogreenL}{RGB}{198,235,213}
\definecolor{panelbg}{RGB}{246,249,252}
\definecolor{encbar}{RGB}{226,235,247}
\definecolor{cmpbar}{RGB}{232,246,237}
\definecolor{llmbar}{RGB}{253,242,208}
\definecolor{txtgray}{RGB}{95,95,95}
\definecolor{txtblue}{RGB}{40,90,150}
\definecolor{firered}{RGB}{214,64,38}
\definecolor{grpP}{HTML}{2A78D6}
\definecolor{grpB}{HTML}{C2458A}
\definecolor{grpW}{HTML}{4A3AA7}
\definecolor{grpO}{RGB}{150,150,150}
\definecolor{tomeblue}{HTML}{2A78D6}
\definecolor{gtgray}{RGB}{90,90,90}
\tikzset{
  ovbar/.style={rounded corners=3pt,line width=0.6pt,align=center,inner sep=2pt},
  ovchip/.style={rounded corners=2pt,draw,line width=0.5pt,fill=white,align=center,
    font=\scriptsize,inner sep=1.5pt},
  vtok/.style={draw=vblue,fill=vblueL,line width=0.3pt,minimum size=1.4mm,inner sep=0pt},
  gtok/.style={draw=ogreen,fill=ogreenL,line width=0.3pt,minimum size=1.4mm,inner sep=0pt},
  grp/.style={draw=fgray,line width=0.4pt,rounded corners=1pt,inner sep=0pt},
  flowarr/.style={-{Stealth[length=1.6mm]},line width=0.9pt,fgray},
  qarr/.style={-{Stealth[length=1.8mm]},line width=1.1pt,qorange},
  tokpt/.style={circle,draw=white,line width=0.25pt,minimum size=1.5mm,inner sep=0pt},
  seed/.style={diamond,draw=qorange,line width=0.9pt,minimum size=2.6mm,inner sep=0pt},
  ctr/.style={diamond,draw=black!75,line width=0.5pt,minimum size=2.4mm,inner sep=0pt},
  trajmid/.style={circle,fill=white,line width=0.5pt,minimum size=1.1mm,inner sep=0pt},
  traj/.style={-{Stealth[length=1.5mm,width=1.3mm]},line width=0.75pt,line join=round,shorten >=1.35mm},
  trajshort/.style={line width=0.75pt},
  plan/.style={black!55,line cap=round},
  massprior/.style={fill=black!12},
  masstick/.style={black!60,line width=0.4pt},
  bary/.style={circle,draw=ogreen!70!black,fill=ogreen,line width=0.4pt,minimum size=1.9mm,inner sep=0pt},
  seedbox/.style={draw=white,line width=0.55pt},
}

\usepackage{algorithm}
\usepackage{algpseudocode}
\usepackage{amsthm}
\theoremstyle{remark}

\usepackage{tcolorbox}
\tcbuselibrary{skins}

\definecolor{quotepromptblue}{HTML}{365D85}
\definecolor{quotepromptteal}{HTML}{287D72}

\definecolor{bestb}{HTML}{92c5de}
\definecolor{secondb}{HTML}{E1EEFA}
\definecolor{cvprblue}{rgb}{0.21,0.49,0.74}
\usepackage[pagebackref,breaklinks,colorlinks,allcolors=cvprblue]{hyperref}
\usepackage{array}

\def\confName{CVPR}
\def\confYear{2027}

\title{QUOTE: Query-Anchored Unbalanced Optimal Transport\\for Efficient Video Temporal Grounding}

\author{
An Yu \quad Ting Yu Tsai \quad Yu-Fan Lin \quad Zhenfei Zhang\\[4pt]
Felix X.-F. Ye \quad Xin Li \quad Ming-Ching Chang\\[6pt]
{\small State University of New York at Albany, Albany, NY, USA}
}
\begin{document}
% \raggedbottom
\twocolumn[{%
\renewcommand\twocolumn[1][]{#1}%
\maketitle

\begin{center}
  \includegraphics[width=\textwidth]{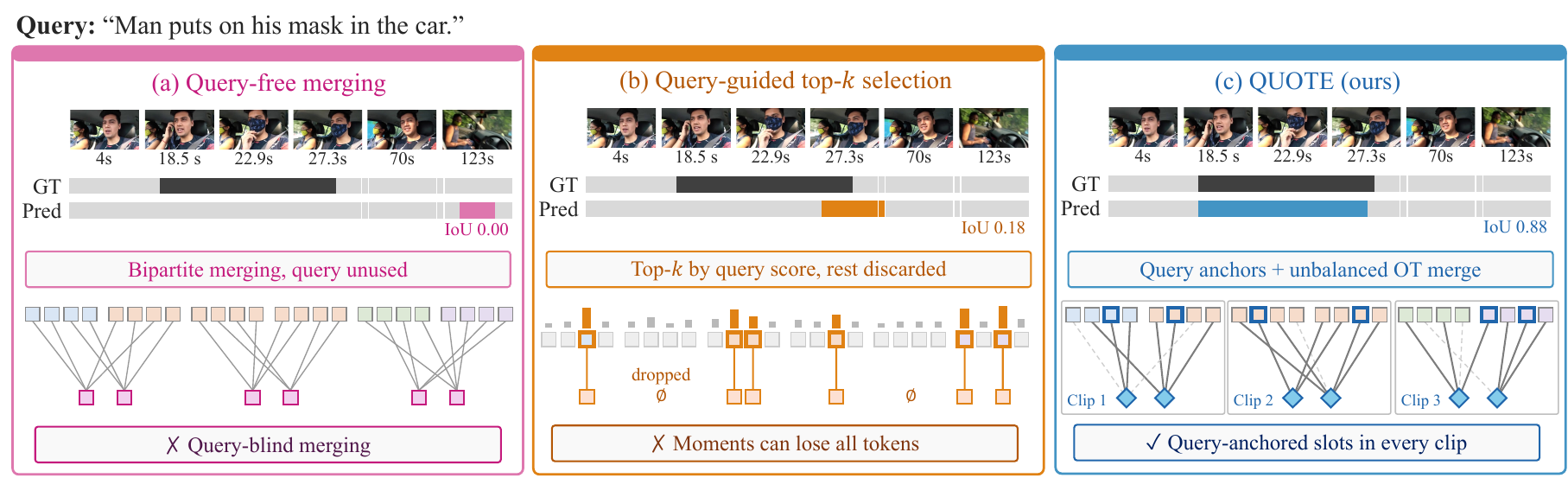}
  \captionof{figure}{\textbf{Visual-token reduction.}
  (a) Query-free merging~\cite{bolya2023tome} aggregates tokens
  by visual similarity and may dilute query-relevant evidence.
  (b) Query-guided top-$K$ selection~\cite{fan2026groundvts}
  discards unselected tokens, potentially leaving frames
  without retained representations.
  (c) QUOTE uses query-anchored unbalanced transport to
  aggregate source tokens while allocating output slots
  to every clip.}
  \label{fig:teaser}
\end{center}

}]

\begin{abstract}

Dense frame sampling improves temporal coverage for video temporal grounding, yet substantially increases the visual-token cost of video large language models, while query-agnostic compression risks diluting query-relevant evidence under tight budgets. We propose \textbf{QUOTE}, a parameter-free Query-Anchored Unbalanced Optimal Transport compressor integrated into standard projector and LoRA fine-tuning. Within each clip, QUOTE uses query similarity to initialize anchors and source priors, refines anchors with clip features, and merges source tokens via KL-unbalanced transport, whose relaxed marginals reduce the transported mass of poorly matched tokens. We evaluate QUOTE across three benchmarks on LLaVA-NeXT-Video, plus Charades-STA on LLaVA-OneVision and Qwen2.5-VL. On QVHighlights, compressing 128 frames to 576 tokens ($3.13\%$ retention) outperforms ToMe by 3.93 test R1-avg points at the same budget, and surpasses the uncompressed 16-frame baseline by 15.05 points using one-quarter as many visual tokens. On Charades-STA, compressing 32 frames to 288 tokens yields a 1.35$\times$ speedup in time to first token and reduces peak GPU memory by $11\%$ over the uncompressed input. 

\end{abstract}
    
%%%%%%
% 分成5段，第一段：任务与压缩需求， 需要回答：为什么 VMR 需要考虑视觉 token 预算？第二段：已有方法与不足。 需要回答：现有 reduction 策略为什么可能不适合紧预算下的定位？第三段：QUOTE 的核心设计， 需要回答：QUOTE 如何回应这些不足？第四段：主要实验结论， 需要回答：方法实际带来了什么收益？第五段：贡献
%%%%%%%
\section{Introduction}
\label{sec:intro}
% \vspace{-2mm}
\begin{figure*}[t]
  \centering
  \includegraphics[width=0.95\textwidth]{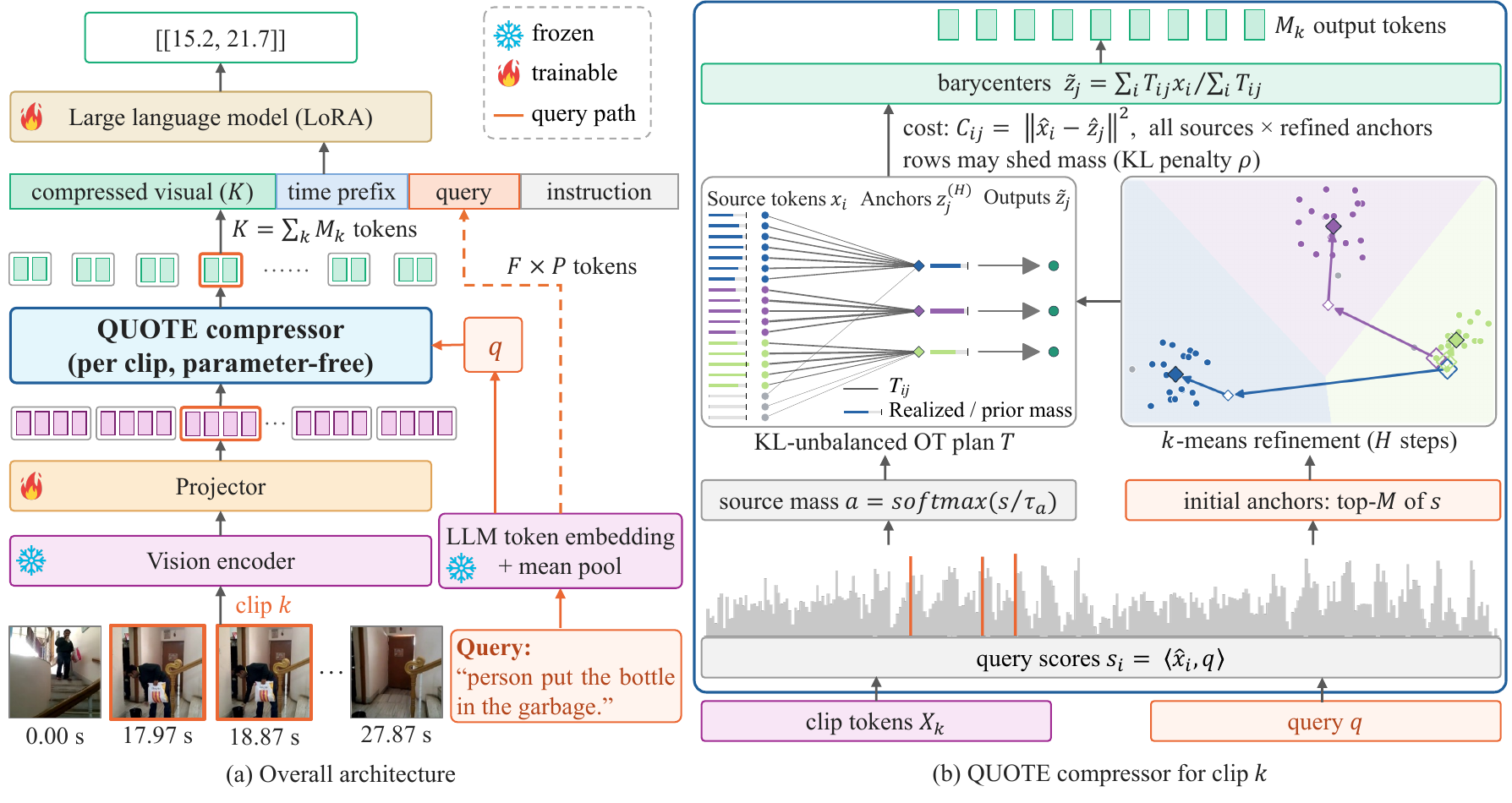}
  % \caption{Overview of QUOTE.
  % (a) Frames pass the frozen vision encoder and the trained projector; the parameter-free
  % compressor, guided by the mean-pooled query embedding $\mathbf{q}$, reduces every clip $k$ to $M_k$
  % tokens ($\sum_k M_k=K$), which precede the time prefix, query and instruction in the input of the
  % LoRA-tuned LLM. The output is an actual prediction of our model.
  % (b) Within a clip, the query scores (real; orange: top-$M$) set the source mass and the initial
  % anchors; $H$ $k$-means steps refine the anchors, and a KL-unbalanced plan from all original tokens
  % to the refined anchors yields transport-weighted barycenters. The refinement and transport panels
  % are illustrative; gray outliers shed most of their mass.}
  \vspace{-3mm}
  \caption{Overview of QUOTE. (a) A frozen vision encoder and trained projector produce visual tokens. Guided by the mean-pooled query embedding $\mathbf{q}$, QUOTE compresses each clip $k$ to $M_k$ tokens ($\sum_k M_k=K$) before the LoRA-tuned LLM predicts the target interval. (b) Within clip $k$, query scores set source mass priors and initialize the anchors (orange: top-$M$). After $H$ refinement steps, KL-unbalanced transport aggregates source tokens into weighted barycenters.}
  \vspace{-3mm}
  \label{fig:overview}
\end{figure*}

% 第一段：时间定位需要充分的视频观测，而 video LLM 接收这些观测需要付出 token 成本。
Video temporal grounding, also known as video moment retrieval,
aims to localize the temporal interval corresponding to a natural-language query within an untrimmed video~\cite{gao2017tall,krishna2017dense,lei2021qvhighlights}.
Recent advances in pretrained video large language models (Video-LLMs) have enabled temporal grounding through fine-tuning, leveraging their vision-language representations and generative capabilities~\cite{huang2024vtimellm,ren2024timechat,lu2024llavamr}.
Despite their effectiveness, the substantial visual-token overhead poses a challenge under constrained token budgets.
For instance, LLaVA-NeXT-Video~\cite{zhang2024llavanextvideo} generates 144 visual tokens per frame, resulting in 4,608 tokens for a 32-frame video, even before accounting for the text prompt. 
Under a fixed token budget, increasing temporal sampling density or processing longer videos becomes challenging.
Simply reducing the number of sampled frames, however, sacrifices temporal granularity and risks missing brief yet query-relevant evidence.
Token compression offers an alternative by accommodating denser frame sampling within the same budget, raising a fundamental question: \textbf{\emph{which evidence
to preserve} when few visual tokens remain}
(\cref{fig:teaser}).

% 第二段：围绕 query-free aggregation 和 query-guided selection 两种代表性思路展开， 用 query 指导聚合，以及在紧预算下保留时间覆盖。
Existing token reduction strategies broadly fall into two categories: query-free aggregation and
query-guided selection.
Query-free aggregation merges or clusters visually similar
tokens~\cite{bolya2023tome,jin2024chatunivi} without explicitly considering their relevance to the query.
Under tight token budgets, such aggregation may dilute query-relevant evidence, particularly when it involves visually inconspicuous regions or brief events
(\cref{fig:teaser}(a)).
In contrast, query-guided methods prioritize tokens using query relevance, through learned
pre-LLM selection in GroundVTS~\cite{fan2026groundvts} or question-attention
pruning after spatiotemporal merging in PruneVid~\cite{huang2024prunevid}.
However, direct global top-$K$ selection, as in GroundVTS, discards unselected tokens rather than incorporating their information into the retained representation.
Moreover, when relevance scores underestimate useful evidence, certain frames may receive no selected tokens, potentially compromising temporal coverage
(\cref{fig:teaser}(b)).
These limitations motivate a query-guided aggregation strategy that preserves clip-level coverage while prioritizing relevant visual evidence under tight token budgets.

% 第三段：突出 query anchoring、support refinement 和 unbalanced aggregation 各自的作用
To address these challenges, we propose \textbf{QUOTE (Query-Anchored Unbalanced Optimal Transport)}, a parameter-free visual-token compressor that leverages the query
to guide aggregation under a fixed visual-token budget
(\cref{fig:teaser}(c) and \cref{fig:overview}).
QUOTE partitions the video into short clips and allocates at least one output token per clip to maintain temporal coverage.
Within each clip, query similarity initializes the output anchors and sets
the prior transport mass of each source token.
The anchors are subsequently refined using clip features to account for content
beyond the initially selected tokens.
A KL-unbalanced transport
plan~\cite{chizat2018scaling,sejourne2019sinkhorn} connects all original tokens
to the refined anchors, and compressed tokens are formed as
transport-weighted averages of the original features.
By relaxing both source and target mass constraints, this formulation allows
tokens poorly matched to the anchors to transport less than their prior mass.
QUOTE is integrated between the multimodal projector and the LLM during standard projector and LoRA fine-tuning, without introducing additional trainable parameters.

% 第四段： 主要性能结果 + 实际效率 + 一句消融结论
We evaluate QUOTE on Charades-STA~\cite{gao2017tall}, QVHighlights~\cite{lei2021qvhighlights}, and ActivityNet Captions~\cite{krishna2017dense}
using LLaVA-NeXT-Video~\cite{zhang2024llavanextvideo}, with additional experiments on LLaVA-OneVision~\cite{li2024llavaonevision}
and Qwen2.5-VL~\cite{bai2025qwen25vl}.
Across all three benchmarks, QUOTE outperforms ToMe under tight visual-token budgets.
On the QVHighlights test split, QUOTE compresses 128 frames
to 576 visual tokens (3.13\% retention), outperforming
ToMe~\cite{bolya2023tome} by 3.93 R1-avg points at the same token budget.
It also exceeds the uncompressed 16-frame baseline by
15.05 points while using one-quarter as many visual tokens.
On Charades-STA with LLaVA-NeXT-Video, compressing 32 frames to 288
tokens yields a $1.35\times$ speedup in time to first token and reduces
peak GPU memory by 11\% relative to the uncompressed input.
Ablations confirm the complementary gains of query conditioning, marginal
relaxation, and support refinement under tight token budgets.

% contribution: 方法、机制与消融分析、实验验证
Our main contributions are:
\begin{itemize}[leftmargin=*,itemsep=1pt,topsep=2pt]
  \item We introduce QUOTE, a parameter-free visual-token compressor
  integrated during grounding fine-tuning that combines query guidance,
  support refinement, and KL-unbalanced aggregation while allocating
  output tokens to every clip under a prescribed budget.

  \item We characterize source mass adaptation under relaxed marginals and
  validate query conditioning, marginal relaxation, and support refinement
  through controlled ablations across token budgets and backbones.

  \item We evaluate QUOTE across three benchmarks and three Video-LLM
  backbones. QUOTE consistently outperforms query-free and query-guided
  baselines under tight budgets while reducing time-to-first-token latency
  and peak GPU memory over uncompressed inference.
\end{itemize}

\section{Related Work}
\label{sec:related}

\noindent
\textbf{Temporal grounding of language queries.}
Temporal grounding aims to localize the temporal interval described by a natural-language query in an untrimmed video~\cite{gao2017tall,krishna2017dense,lei2021qvhighlights}.
Specialized models score or regress windows from pre-extracted clip features~\cite{zhang2020learning,lei2021qvhighlights,liu2022umt,moon2023qddetr,moon2023cgdetr,lin2023univtg,liu2024r2tuning}.
Video-LLMs instead generate timestamps as text and become time-aware through boundary-sensitive tuning, timestamp-aware frame encoding, time tokens, or timestamps in the prompt or frames~\cite{huang2024vtimellm,ren2024timechat,huang2024lita,guo2025vtgllm,guo2025trace,wang2025groundedvideollm,chen2024timemarker,rodriguez2024chrono,wu2025numpro}, grounded instruction data~\cite{qian2024momentor,wang2024hawkeye,zeng2025timesuite,liu2024etbench}, and reinforcement post-training~\cite{wang2025timer1,li2025videochatr1}.
LLaVA-MR~\cite{lu2024llavamr} and VTG-LLM~\cite{guo2025vtgllm} compress frames to fit the context, but neither compressor reads the query.

\noindent
\textbf{Visual-token reduction for multimodal LLMs.}
Visual tokens are reduced by resamplers trained to compress features~\cite{alayrac2022flamingo,li2023blip2,li2024llamavid,li2024tokenpacker,ye2024vocollama,shu2025videoxl} or, in a trained model, by pruning low-attention tokens inside the LLM~\cite{chen2024fastv,xing2025pyramiddrop}, keeping dominant or non-redundant tokens~\cite{shang2025prumerge,yang2025visionzip}, or merging similar ones~\cite{bolya2023tome,tran2024pitome,choi2024vidtldr,lee2024videotokenmerging}. Video methods further exploit temporal redundancy~\cite{jin2024chatunivi,tao2025dycoke,shen2025fastvid,shao2025holitom,xu2024slowfastllava}.
Visual redundancy alone may miss the evidence that a grounding query needs.
Query-aware methods use text-to-vision attention inside the LLM~\cite{zhang2025sparsevlm,huang2024prunevid}, instruction-conditioned diversity~\cite{zhang2025cdpruner}, query-guided frame selection~\cite{shen2024longvu,liu2025bolt}, or learned selectors~\cite{li2025qtsplus,fan2026groundvts}.
QuoTA~\cite{luo2026quota} scores frames with an auxiliary multimodal LLM to set per-frame token budgets, then reduces each frame without the query. GroundVTS~\cite{fan2026groundvts} and SemVID~\cite{li2026semvid} prune grounding tokens via learned top-$K$ selection or evidence allocation.
QUOTE needs neither an auxiliary scorer nor a learned selector: it reaches the full budget before the first LLM layer and uses query similarity within each clip to anchor outputs and weight sources, merging rather than discarding non-anchor tokens.

\noindent
\textbf{Optimal transport for tokens.}
Entropic optimal transport~\cite{cuturi2013sinkhorn,benamou2015iterative,peyre2019computational} has recently been used to aggregate pruned tokens into attention-guided anchors~\cite{li2026aot}, to allocate budgets between neighboring frames from their transport cost~\cite{kang2026ottvid}, and to keep the token subset closest to the full set in 2-Wasserstein distance~\cite{chen2026otprune}.
Closest to ours, AVIOT~\cite{yin2026aviot} learns a question-conditioned balanced transport module over multi-granularity frame features for video QA.
Unbalanced transport relaxes marginals with divergence penalties~\cite{liero2018optimal,chizat2018scaling,sejourne2019sinkhorn}, handling unequal counts in detection~\cite{deplaen2023uot}, minibatch outliers~\cite{fatras2021unbalanced}, and partially relevant clips~\cite{li2026holmes}.
QUOTE instead uses parameter-free KL-unbalanced transport over post-projector clip tokens with query-guided anchors and priors, letting poorly matched tokens shed mass.

\section{Method}
\label{sec:method}

QUOTE compresses projected visual tokens to a prescribed budget
before the LLM, without adding trainable parameters
(\cref{fig:overview}(b), \cref{alg:compressor}).
After partitioning the video into short clips, it uses query similarity
to allocate at least one output slot per clip, initialize anchors,
and set source mass priors (\cref{sec:method-budget}).
The anchors are then refined using clip features
(\cref{sec:method-refine}).
Finally, a KL-unbalanced optimal transport (UOT)
plan~\cite{chizat2018scaling,sejourne2019sinkhorn}
aggregates all original tokens onto the refined support within each
clip (\cref{sec:method-uot}).

%-------------------------------------------------------------------------
\subsection{Setup}
\label{sec:method-setup}

Let $\mathbf{V}\in\mathbb{R}^{F\times P\times D}$ denote the projected visual
features of $F$ sampled frames, with $P$ tokens per frame and LLM embedding
dimension $D$.
Assuming $S$ divides $F$, we partition the frames into $F'=F/S$ consecutive
clips of $S$ frames, each containing $N=SP$ source tokens.
For an integer budget $K$ with $F'\leq K\leq FP$, QUOTE compresses the clips
separately into exactly $K$ output tokens in total, with retention ratio
$K/(FP)$. Allocating at least one slot to every clip preserves clip-level
temporal coverage across the video.
For nonzero $\mathbf{u}$, we write
$\hat{\mathbf{u}}=\mathbf{u}/\|\mathbf{u}\|_2$, and
$\langle\cdot,\cdot\rangle$ denotes the inner product.
The supplementary material summarizes the notation.

\noindent
\textbf{Query representation.}
We extract the query span using fixed prompt markers and obtain its token
embeddings $\mathbf{e}_1,\ldots,\mathbf{e}_L\in\mathbb{R}^{D}$ from the LLM's
input embedding table.
Mean pooling followed by $\ell_2$ normalization gives
\begin{equation}
  \bar{\mathbf{e}}=\frac{1}{L}\sum_{\ell=1}^{L}\mathbf{e}_\ell,
  \qquad
  \mathbf{q}=\bar{\mathbf{e}}/\|\bar{\mathbf{e}}\|_2 .
  \label{eq:query}
\end{equation}
Cosine similarity between projected visual tokens and $\mathbf{q}$ scores
query relevance without an extra alignment module, as projector fine-tuning
aligns both spaces (\cref{sec:method-packing}).
The LLM still receives the query in its prompt.

\subsection{Query-guided initialization}
\label{sec:method-budget}

Clip $k$ receives $M_k\in\{1,\ldots,N\}$ output slots, with
$\sum_{k=1}^{F'}M_k=K$.
Frame scores are
$\gamma_f=\langle\widehat{\bar{\mathbf{v}}}_f,\mathbf{q}\rangle$,
where $\bar{\mathbf{v}}_f=P^{-1}\sum_{p=1}^{P}\mathbf{v}_{f,p}$.
We collect clip scores $\Gamma_k=\sum_{f\in\text{clip }k}\gamma_f$
in $\boldsymbol{\Gamma}$ and set
$\mathbf{w}=\mathrm{softmax}(\boldsymbol{\Gamma}/\tau_c)$,
with $\tau_c>0$.
Starting from
$M_k=\min\!\bigl(N,\max(1,\lfloor K w_k\rfloor)\bigr)$,
we adjust one slot per iteration until $\sum_kM_k=K$, recomputing
$r_k=K w_k-M_k$ at each step.
For a deficit, we add one slot to a clip with maximal $r_k$ among those
with $M_k<N$. For a surplus, we remove one from a clip with minimal
$r_k$ among those with $M_k>1$.

Clips with $M_k=N$ pass through unchanged. For each remaining clip, we omit the clip index and write $M=M_k$.
For source tokens $\{\mathbf{x}_i\}_{i=1}^{N}$, let
$s_i=\langle\hat{\mathbf{x}}_i,\mathbf{q}\rangle$ and
$\mathbf{s}=(s_1,\ldots,s_N)$.
We initialize the $M$ anchors by
\begin{equation}
  \mathcal{A}=\mathrm{sort}\big(\mathrm{top}\text{-}M(\mathbf{s})\big),
  \qquad
  \mathbf{z}^{(0)}_j=\mathbf{x}_{\mathcal{A}_j},
  \label{eq:anchors}
\end{equation}
where $\mathrm{top}\text{-}M$ returns the indices of the $M$ highest-scoring
tokens, and $\mathrm{sort}$ orders these indices increasingly.
We use the source mass prior
$\mathbf{a}=\mathrm{softmax}(\mathbf{s}/\tau_a)$,
with temperature $\tau_a>0$, and the uniform target mass prior
$\mathbf{b}=M^{-1}\mathbf{1}_M$.
Higher scores yield larger source mass priors, while UOT determines the actual
aggregation weights (\cref{sec:method-uot}).
%-------------------------------------------------------------------------
\subsection{Support refinement}
\label{sec:method-refine}

Query-selected anchors can concentrate on similar content
(\cref{fig:overview}(b)).
We refine them with $H$ Lloyd-style iterations.
For $t=0,\ldots,H-1$, source tokens are assigned by cosine similarity:
\begin{equation}
  h_i^{(t)}=\operatorname*{arg\,max}_{1\leq j\leq M}
       \langle\hat{\mathbf{x}}_i,\hat{\mathbf{z}}^{(t)}_j\rangle,
  \qquad
  \mathcal{I}^{(t)}_j=\{i:h_i^{(t)}=j\}.
  \label{eq:refine-assignment}
\end{equation}
Anchors are updated by unweighted averaging of the assigned,
unnormalized features:
\begin{equation}
  \mathbf{z}^{(t+1)}_j=
  \begin{cases}
    \displaystyle\frac{1}{|\mathcal{I}^{(t)}_j|}
      \sum_{i\in\mathcal{I}^{(t)}_j}\mathbf{x}_i,
      & |\mathcal{I}^{(t)}_j|>0,\\
    \mathbf{z}^{(t)}_j, & |\mathcal{I}^{(t)}_j|=0.
  \end{cases}
  \label{eq:refine-update}
\end{equation}
The refined anchors $\mathbf{z}_j=\mathbf{z}^{(H)}_j$ define the transport
support.
UOT retains source prior $\mathbf{a}$ and connects all original tokens to all
refined anchors without hard-assignment masking.

\begin{algorithm}[t]
  \caption{QUOTE compressor}
  \label{alg:compressor}
  \footnotesize
  \begin{algorithmic}[1]
    \Require features $\mathbf{V}\in\mathbb{R}^{F\times P\times D}$, query tokens
      $\mathbf{e}_{1:L}$, budget $K$
    \Ensure compressed tokens $\tilde{\mathbf{Z}}\in\mathbb{R}^{K\times D}$
    \State $\mathbf{q}\gets\bar{\mathbf{e}}/\|\bar{\mathbf{e}}\|_2$
      \Comment{\cref{eq:query}}
    \State $\{M_k\}\gets$ integer budgets from $\mathrm{softmax}(\boldsymbol{\Gamma}/\tau_c)$
      \Comment{\cref{sec:method-budget}}
    \For{$k=1,\dots,F'$}
      \State $\mathbf{x}_{1:N}\gets$ tokens of clip $k$;\; $M\gets M_k$
      \State \textbf{if} $M=N$ \textbf{then} $\tilde{\mathbf{Z}}^{(k)}\gets\mathbf{x}_{1:N}$;
        \textbf{continue}
      \State $s_i\gets\langle\hat{\mathbf{x}}_i,\mathbf{q}\rangle$;\;
        $\mathbf{a}\gets\mathrm{softmax}(\mathbf{s}/\tau_a)$;\;
        $\mathbf{b}\gets\tfrac{1}{M}\mathbf{1}_M$
      \State $\mathbf{z}_j\gets\mathbf{x}_{\mathcal{A}_j}$ with
        $\mathcal{A}=\mathrm{sort}(\mathrm{top}\text{-}M(\mathbf{s}))$
        \Comment{\cref{eq:anchors}}
      \For{$t=1,\dots,H$}
        \State $h_i\gets\arg\max_j\langle\hat{\mathbf{x}}_i,\hat{\mathbf{z}}_j\rangle$
          \Comment{\cref{eq:refine-assignment}}
        \State $\mathbf{z}_j\gets\operatorname{mean}\{\mathbf{x}_i:h_i{=}j\}$ if nonempty
          \Comment{\cref{eq:refine-update}}
      \EndFor
      \State $C_{ij}\gets\|\hat{\mathbf{x}}_i-\hat{\mathbf{z}}_j\|_2^2$;\;
        $\rho\gets\lambda\,\mathrm{mean}(\mathbf{C})$
      \State $\widehat{\mathbf{T}}\gets\textsc{UOT}(\mathbf{C},\mathbf{a},\mathbf{b};\varepsilon,\rho)$
        \Comment{\cref{eq:uot}}
      \State $c_j\gets\sum_i\widehat{T}_{ij}$ for $j=1,\ldots,M$
      \State $\tilde{\mathbf{z}}_j\gets\sum_i\widehat{T}_{ij}\mathbf{x}_i/\max(c_j,\delta)$
        \Comment{\cref{eq:bary}}
      \State $\tilde{\mathbf{z}}_j\gets\mathbf{e}_{\varnothing}$ if $c_j<\tau_{\mathrm{drop}}$
      \State $\tilde{\mathbf{Z}}^{(k)}\gets[\tilde{\mathbf{z}}_j]_{j=1}^{M}$
    \EndFor
    \State \Return $[\tilde{\mathbf{Z}}^{(1)};\dots;\tilde{\mathbf{Z}}^{(F')}]$
  \end{algorithmic}
\end{algorithm}

%-------------------------------------------------------------------------
\subsection{Unbalanced transport merging}
\label{sec:method-uot}

The refined anchors define the transport support, and a KL-unbalanced plan
determines how the original tokens are aggregated into output slots.

\noindent
\textbf{Cost and objective.}
We use squared distances between normalized features:
\begin{equation}
  C_{ij}=\|\hat{\mathbf{x}}_i-\hat{\mathbf{z}}_j\|_2^2
        =2-2\langle\hat{\mathbf{x}}_i,\hat{\mathbf{z}}_j\rangle
        \in[0,4].
  \label{eq:cost}
\end{equation}
Using generalized KL divergence,
$\mathrm{KL}(\boldsymbol{\alpha}\|\boldsymbol{\beta})
=\sum_i[\alpha_i\log(\alpha_i/\beta_i)-\alpha_i+\beta_i]$,
we solve
\begin{equation}
\begin{aligned}
  \mathbf{T}^{\star}&=\operatorname*{arg\,min}_{\mathbf{T}\geq0}\;
  \langle\mathbf{T},\mathbf{C}\rangle
   +\varepsilon\,\mathrm{KL}(\mathbf{T}\|\mathbf{a}\mathbf{b}^{\top})\\
  &\quad+\rho\,\mathrm{KL}(\mathbf{T}\mathbf{1}_M\|\mathbf{a})
   +\rho\,\mathrm{KL}(\mathbf{T}^{\top}\mathbf{1}_N\|\mathbf{b}).
\end{aligned}
\label{eq:uot}
\end{equation}
The first two terms define entropic
transport~\cite{cuturi2013sinkhorn,peyre2019computational}.
Finite $\rho$ relaxes both marginal constraints, whereas $\rho\to\infty$
recovers balanced entropic OT with marginals $\mathbf{a}$ and $\mathbf{b}$.
We set $\rho=\lambda\,\mathrm{mean}(\mathbf{C})$ per clip.
We use log-domain unbalanced
Sinkhorn~\cite{chizat2018scaling,sejourne2019sinkhorn}
with damping $\kappa=\rho/(\rho+\varepsilon)$ and a finite
$\varepsilon$-scaling schedule, through the unbalanced solver in
FlashSinkhorn~\cite{ye2026flashsinkhorn}.
The finite schedule yields an approximate plan $\widehat{\mathbf{T}}$,
with solver details in the supplementary material.

\begin{table*}[t]
  % \caption{Temporal grounding performance on QVHighlights at aggressive visual-token budgets, on the validation
  % and test splits. Ret. denotes the fraction of the 18{,}432 input tokens (128 frames) that is retained; the
  % uncompressed 128-frame input exceeds the context of the LLM, so the uncompressed row samples 16 frames. The
  % generated windows carry no confidence scores, so mAP ranks them in generation order. Results at $2{,}304$ and
  % $1{,}152$ tokens are in the supplementary material.}
  \caption{Temporal grounding on QVHighlights validation and test splits with LLaVA-NeXT-Video under tight token budgets. Ret.\ is retention relative to 18,432 input tokens (128 frames), while the uncompressed 16-frame baseline fits the LLM context. mAP ranks predictions in generation order without confidence scores. Results at 2,304 and 1,152 tokens are in the supplementary material.}
  \vspace{-2mm}
  \label{tab:qvh_result}
  \centering
  \resizebox{1.0\linewidth}{!}{
  \begin{tabular}{@{}lrrrrrrrrrrrrrr@{}}
    \toprule
    & & & \multicolumn{6}{c}{Validation} & \multicolumn{6}{c}{Test} \\
    \cmidrule(lr){4-9}\cmidrule(l){10-15}
    Method & Tokens & Ret. & R1@0.5 $\uparrow$ & R1@0.7 $\uparrow$ & R1-avg $\uparrow$ & mIoU $\uparrow$ & mAP $\uparrow$
    & mAP@0.5 $\uparrow$ & R1@0.5 $\uparrow$ & R1@0.7 $\uparrow$ & R1-avg $\uparrow$ & mIoU $\uparrow$ & mAP $\uparrow$
    & mAP@0.5 $\uparrow$ \\
    \midrule
    No compression, 16f & 2{,}304 & -- & 52.77 & 28.19 & 40.48 & 47.78 & 23.52 & 45.16
                        & 50.91 & 28.92 & 39.91 & 47.68 & 23.56 & 44.90 \\
    \midrule
    ToMe~\cite{bolya2023tome} & 576 & 3.13\% & 64.90 & 42.71 & 53.81 & 57.57 & 33.68 & 55.52
                        & 61.80 & 40.27 & 51.03 & 55.89 & 32.28 & 54.15 \\
    \textbf{QUOTE (ours)}
         & 576 & 3.13\% & \textbf{67.29} & \textbf{47.42} & \textbf{57.36} & \textbf{59.79} & \textbf{37.81} & \textbf{57.86}
                        & \textbf{66.73} & \textbf{43.19} & \textbf{54.96} & \textbf{58.58} & \textbf{35.58} & \textbf{58.52} \\
    \midrule
    
    ToMe~\cite{bolya2023tome} & 288 & 1.56\% & 58.77 & 36.65 & 47.71 & 53.13 & 29.62 & 50.99
                        & 58.24 & 31.13 & 44.69 & 51.59 & 27.08 & 50.82 \\
    \textbf{QUOTE (ours)}
         & 288 & 1.56\% & \textbf{61.03} & \textbf{37.55} & \textbf{49.29} & \textbf{54.09} & \textbf{30.29} & \textbf{52.22}
                        & \textbf{58.43} & \textbf{33.85} & \textbf{46.14} & \textbf{52.18} & \textbf{27.97} & \textbf{50.86} \\
    \bottomrule
  \end{tabular}}
  \vspace{-3mm}
\end{table*}

\noindent
\textbf{Effect of marginal relaxation.}
For the zero-entropy problem ($\varepsilon=0$) with $\rho>0$,
let $\mathbf{T}^{0}$ be an optimal plan with marginals
$\mathbf{r}=\mathbf{T}^{0}\mathbf{1}_M$ and
$\mathbf{c}=(\mathbf{T}^{0})^{\top}\mathbf{1}_N$.
Optimality gives
\begin{equation}
  \frac{r_i}{a_i}\frac{c_j}{b_j}
  =\exp\!\big(-C_{ij}/\rho\big),
  \label{eq:kkt}
\end{equation}
for $T^{0}_{ij}>0$, with $\geq$ replacing $=$ when $T^{0}_{ij}=0$.
When the target mass ratio $c_j/b_j$ stays near one, a large
$C_{ij}/\rho$ requires a small source mass ratio $r_i/a_i$,
illustrating how poorly matched tokens can shed mass
(\cref{fig:overview}(b)). The supplementary material extends this
characterization to the entropic objective ($\varepsilon>0$).

\noindent
\textbf{Barycentric merge.}
We aggregate the \emph{unnormalized} source features using the approximate plan:
\begin{equation}
  \tilde{\mathbf{z}}_j=
  \frac{\sum_{i=1}^{N}\widehat{T}_{ij}\mathbf{x}_i}
       {\max(\sum_{i=1}^{N}\widehat{T}_{ij},\delta)},
  \qquad j=1,\ldots,M,
  \label{eq:bary}
\end{equation}
where $\delta>0$ stabilizes the denominator.
A source token may contribute to multiple slots.
If $\sum_i\widehat{T}_{ij}<\tau_{\mathrm{drop}}$, we replace the output
with $\mathbf{e}_{\varnothing}$, a non-trainable running mean of clip
tokens frozen after initialization.
Each clip emits exactly $M$ tokens.
We concatenate clips in temporal order, preserving the initial anchor-index
order within each clip, to obtain
$\tilde{\mathbf{Z}}\in\mathbb{R}^{K\times D}$.
%-------------------------------------------------------------------------
\subsection{Training and backbone integration}
\label{sec:method-packing}

The compressor adds no learned parameters or auxiliary loss.
Language-model loss gradients reach the projector through the barycenters, reconstructed plan $\widehat{\mathbf{T}}$, refined means, and query-conditioned source prior $\mathbf{a}$, implicitly aligning projected visual features with the uncontextualized token-embedding space of $\mathbf{q}$.
Gradients do not pass through discrete choices (top-$M$ indices, integer budgets, and hard assignments), and we detach the mean cost used to set $\rho$.
Qwen2.5-VL~\cite{bai2025qwen25vl} merges two frames into each temporal patch and encodes
absolute time and spatial coordinates in its multimodal rotary positions. Each clip is
one temporal patch, and each output inherits its initial anchor's position.

%-------------------------------------------------------------------------

\subsection{Complexity}
\label{sec:method-complexity}

For a clip with $N$ sources and $M$ slots, the query scores cost $O(ND)$, and in each
refinement step, the cost matrix and the barycenters each cost $O(NMD)$.
Each of the $I$ solver updates costs at most $O(NMD)$ because the fused Sinkhorn kernel recomputes costs from the features. 
Since $\sum_kM_k=K$, video compression costs $O\big((H+I)\,NKD\big)$, 
linear in the budget and clip size, with no interaction between clips.
The number of solver updates $I$ depends only on $\varepsilon$, the scaling factor, 
and feature diameter, and is at most 12 in all our settings.
For LLaVA-NeXT-Video with $F=32$ and $K=288$ ($N=288$, $D=4{,}096$, $H=3$), the
matrix products of the compressor total below 20 GFLOPs per video.
One forward pass of the 7B LLM over the 4,320 removed tokens costs at least
58 TFLOPs at 2 FLOPs per parameter and token, over three orders of magnitude
larger. \Cref{sec:exp-efficiency} reports measured latency and memory.

\section{Experiments}
\label{sec:experiments}

\subsection{Setup}
\label{sec:exp-setup}

%%%%%%%%%%%%
%%% Charades 主結果
%%%%%%%%%%%%
% \setlength{\textfloatsep}{8pt plus 2pt minus 2pt}
\begin{table}[t]
  % \caption{Temporal grounding performance on Charades under different visual-token budgets. Ret. denotes the fraction of visual tokens retained relative to the 4,608-token input; the uncompressed 32-frame input exceeds the 4,096-token context of the LLM. Shading marks the \colorbox{bestb}{\textbf{best}} compressor within each budget. $^\dagger$Re-implemented in our setting (\cref{sec:exp-baselines}).}
  \caption{Temporal grounding on Charades-STA with LLaVA-NeXT-Video across token budgets. Ret.\ denotes retention relative to the 4,608-token input (exceeding the 4,096-token LLM context), while uncompressed rows keep all sampled tokens. Shading marks the \colorbox{bestb}{\textbf{best}} compressor per budget. $^\dagger$Adapted to our setting (\cref{sec:exp-baselines}).}
  \vspace{-2mm}
  \label{tab:charades_result}
  \centering
  % \small
  % \setlength{\tabcolsep}{6pt}
  % \renewcommand{\arraystretch}{1.2}
  \resizebox{1.0\linewidth}{!}{
  \begin{tabular}{@{}lrrrrrr@{}}
    \toprule
    Method & Tokens & Ret. & R1@0.5 $\uparrow$ & R1@0.7 $\uparrow$ & R1-avg $\uparrow$ & mIoU $\uparrow$ \\
    \midrule
    No compression, 32f & 4{,}608 & 100\%    & 29.63 & 13.74 & 21.69 & 27.90 \\
    No compression, 16f & 2{,}304 & --   & 56.12 & 33.62 & 44.87 & 49.74 \\
    \midrule
    ToMe~\cite{bolya2023tome}              & 2{,}304 & 50\% & 58.10 & 35.31 & 46.71 & 51.20 \\
    OTT-Vid$^\dagger$~\cite{kang2026ottvid}     & 2{,}304 & 50\%   & 56.57 & 32.32 & 44.44 & 49.96 \\
    \textbf{QUOTE (ours)} & 2{,}304 & 50\%   
    & \cellcolor{bestb}\textbf{58.27} & \cellcolor{bestb}\textbf{35.37} & \cellcolor{bestb}\textbf{46.82} & \cellcolor{bestb}\textbf{51.43} \\
    \midrule
    ToMe~\cite{bolya2023tome}           & 1{,}152 & 25\% & 56.38 & 32.65 & 44.52 & 49.80 \\
    OTT-Vid$^\dagger$~\cite{kang2026ottvid} & 1{,}152 & 25\%   & 53.66 & 32.20 & 42.93 & 48.99 \\
    \textbf{QUOTE (ours)} & 1{,}152 & 25\%
    & \cellcolor{bestb}\textbf{59.00} & \cellcolor{bestb}\textbf{34.69} & \cellcolor{bestb}\textbf{46.85} & \cellcolor{bestb}\textbf{51.52} \\
    \midrule
    ToMe~\cite{bolya2023tome}           & 576 & 12.5\% & 53.86 & 30.76 & 42.31 & 48.24 \\
    OTT-Vid$^\dagger$~\cite{kang2026ottvid} & 576 & 12.5\% & 49.05 & 25.87 & 37.46 & 44.17 \\
    \textbf{QUOTE (ours)} & 576 & 12.5\% 
    & \cellcolor{bestb}\textbf{56.29} & \cellcolor{bestb}\textbf{34.10} & \cellcolor{bestb}\textbf{45.19} & \cellcolor{bestb}\textbf{50.13} \\
    \midrule
    ToMe~\cite{bolya2023tome}           & 288 & 6.25\% & 49.28 & 27.40 & 38.34 & 44.94 \\
    % ToMe           & 288 & 6.25\% 
    % & \cellcolor{secondb}\underline{49.28} & \cellcolor{secondb}\underline{27.40} & \cellcolor{secondb}\underline{38.34} & \cellcolor{secondb}\underline{44.94} \\
    OTT-Vid$^\dagger$~\cite{kang2026ottvid} & 288 & 6.25\% & 38.45 & 21.88 & 30.17 & 36.37 \\
    \textbf{QUOTE (ours)} & 288 & 6.25\% 
    & \cellcolor{bestb}\textbf{56.43} & \cellcolor{bestb}\textbf{31.92} & \cellcolor{bestb}\textbf{44.18} & \cellcolor{bestb}\textbf{49.65} \\
    \bottomrule
  \end{tabular}}
  \vspace{-4mm}
\end{table}

% %%%%%%%%%%%%%%%%%%%%%%%%
\noindent
\textbf{Benchmarks and backbones.}
We evaluate QUOTE on three video temporal grounding benchmarks.
Charades-STA~\cite{gao2017tall} provides sentence-level temporal
annotations for indoor activity videos averaging 30.6 seconds.
QVHighlights~\cite{lei2021qvhighlights} contains 150-second
vlog and news videos, with one or more disjoint moments
annotated per query.
ActivityNet Captions~\cite{krishna2017dense} pairs event
descriptions with temporal intervals in untrimmed videos
averaging about two minutes.
Our main experiments use
LLaVA-NeXT-Video~\cite{zhang2024llavanextvideo} on all
benchmarks, with additional experiments on Charades-STA using
LLaVA-OneVision~\cite{li2024llavaonevision} and
Qwen2.5-VL~\cite{bai2025qwen25vl}.

\noindent
\textbf{Evaluation metrics.}
We report R1@0.5, R1@0.7, their arithmetic mean (R1-avg),
and mean temporal IoU (mIoU).
We additionally report mAP metrics on QVHighlights and
ActivityNet Captions.
For QVHighlights, predicted windows are ranked in generation
order when computing mAP.

\noindent
\textbf{Implementation details.}
The $K$ compressed visual tokens replace the video placeholder
and are concatenated with text in a single input sequence,
following LLaVA~\cite{liu2023llava}.
The visual tokens precede text specifying the video duration,
sampled frame timestamps, frame count, query, and answer format.
Each backbone uses its native chat template.
For LLaVA-OneVision, we append its newline token after the
compressed visual sequence.
For Qwen2.5-VL, we sample videos at 2\,FPS, resize frames
to $336\times336$, and set
$K=\lceil N_{\mathrm{vid}}/16\rceil$, where $N_{\mathrm{vid}}$
is the number of visual tokens before compression.
LLaVA backbones use two-frame clips ($S=2$), and QUOTE sets
$\varepsilon=0.05$ and $\lambda=0.2$, decoding greedily up to
64 tokens (512 on QVHighlights).

% Its token budget therefore varies with video length.

\noindent
\textbf{Training.}
We fine-tune for 15 epochs on 8 A100-80GB GPUs with the
vision encoder frozen, training the multimodal projector
(merger in Qwen2.5-VL) and LLM LoRA adapters with
answer-only language-model loss.

\subsection{Baselines}
\label{sec:exp-baselines}

Within each backbone, controlled comparisons use the same sampled frames,
nominal token budget, and fine-tuning recipe (\cref{sec:exp-setup}).
$^\dagger$ denotes baselines adapted to this controlled setting.
Specifically, AOT$^\dagger$ uses norm-based clip anchors, OTT-Vid$^\dagger$
applies transport-based budget allocation followed by barycentric merging,
and PruneVid$^\dagger$ prunes tokens inside the LLM under a post-selection
cap. Further details are in the supplementary material.

Query-free baselines include ToMe~\cite{bolya2023tome},
AOT$^\dagger$~\cite{li2026aot},
OTT-Vid$^\dagger$~\cite{kang2026ottvid}, and
LLaVA-MR$^\dagger$~\cite{lu2024llavamr}.
Query-aware baselines include
PruneVid$^\dagger$~\cite{huang2024prunevid},
QuoTA$^\dagger$~\cite{luo2026quota}, and
our query top-$K$ selection over four-frame windows, distinct from GroundVTS.
On Qwen2.5-VL, we also evaluate
GroundVTS~\cite{fan2026groundvts} using its released first-stage selector
with single-stage fine-tuning under our recipe.
Its released three-stage model is reported separately
under its original protocol.

%%%%%%%%%%%%
%%% Comparison at 50% visual-token retention
% \cellcolor{bestb}\textbf{} \cellcolor{secondb}\underline{}
%%%%%%%%%%%%
\begin{table}[t]
  \caption{Visual-token reduction methods on Charades-STA with LLaVA-NeXT-Video at nominal 50\% retention (\colorbox{bestb}{\textbf{best}}, \colorbox{secondb}{\underline{second best}}). LLaVA-MR$^\dagger$ uses 2,308 tokens after rounding, and PruneVid$^\dagger$ applies a post-selection cap inside the LLM. $^\dagger$Adapted to our setting (\cref{sec:exp-baselines}).}
  \vspace{-2mm}
  \label{tab:charades_50ret_comparison}
  \centering
  \resizebox{1.0\linewidth}{!}{
  \begin{tabular}{@{}lrrrrrr@{}}
    \toprule Method & Tokens & Ret. & R1@0.5 $\uparrow$ & R1@0.7 $\uparrow$ & R1-avg $\uparrow$ & mIoU $\uparrow$ \\
    \midrule
    No compression, 32f & 4{,}608 & 100\% & 29.63 & 13.74 & 21.69 & 27.90 \\
    No compression, 16f & 2{,}304 & -- & 56.12 & 33.62 & 44.87 & 49.74 \\
    \midrule
    Query top-$K$ selection & 2{,}304 & 50\% & 47.36 & 26.43 & 36.90 & 43.73 \\
    QuoTA$^\dagger$~\cite{luo2026quota}          & 2{,}164 & 47\% & 49.08 & 28.10 & 38.59 & 44.43 \\
    PruneVid$^\dagger$~\cite{huang2024prunevid}      & 2{,}304 & 50\% & 53.55 & 30.65 & 42.10 & 48.11 \\
    LLaVA-MR$^\dagger$~\cite{lu2024llavamr}      & 2{,}308 & 50\% & 52.11 & 30.48 & 41.29 & 47.76 \\
    AOT$^\dagger$~\cite{li2026aot}           & 2{,}304 & 50\% & 56.74 & 33.47 & 45.11 & 50.17 \\
    OTT-Vid$^\dagger$~\cite{kang2026ottvid}       & 2{,}304 & 50\% & 56.57 & 32.32 & 44.44 & 49.96 \\
    ToMe~\cite{bolya2023tome}                    & 2{,}304 & 50\% & \cellcolor{secondb}\underline{58.10} & \cellcolor{secondb}\underline{35.31} & \cellcolor{secondb}\underline{46.71} & \cellcolor{secondb}\underline{51.20} \\
    \textbf{QUOTE (ours)}   & 2{,}304 & 50\% & \cellcolor{bestb}\textbf{58.27} & \cellcolor{bestb}\textbf{35.37} & \cellcolor{bestb}\textbf{46.82} & \cellcolor{bestb}\textbf{51.43} \\
    \bottomrule
  \end{tabular}}
  % \vspace{-3mm}
\end{table}

\begin{table}[t]
  \caption{Temporal grounding on ActivityNet Captions with LLaVA-NeXT-Video across token budgets. Ret.\ denotes retention relative to the 4,608-token input (exceeding the 4,096-token LLM context), while uncompressed rows keep all sampled tokens. $^\dagger$Adapted to our setting (\cref{sec:exp-baselines}).
  % With one prediction and ground-truth window per query, mAP@0.5 equals R1@0.5, so we report mAP@0.75 instead. 
  % $^\dagger$Re-implemented in our setting (\cref{sec:exp-baselines}).
  }
  \vspace{-2mm}
  \label{tab:anet_result}
  \centering
  \setlength{\tabcolsep}{3.5pt}
  \resizebox{1.0\linewidth}{!}{
  \begin{tabular}{@{}lrrrrrrr@{}}
    \toprule
    Method & Tokens (Ret.) & R1@0.5 $\uparrow$ & R1@0.7 $\uparrow$ &
    R1-avg $\uparrow$ & mIoU $\uparrow$ & mAP $\uparrow$ & mAP@0.75 $\uparrow$ \\
    \midrule
    No compression, 32f & 4{,}608 (100\%) & 26.87 & 14.56 & 20.71 & 29.79 & 14.35 & 12.51 \\
    No compression, 16f & 2{,}304 (--) & 45.79 & 26.36 & 36.08 & 44.09 & 25.20 & 22.43 \\
    \midrule
    ToMe~\cite{bolya2023tome}               & 2{,}304 (50\%) & \textbf{46.84} & \textbf{27.59} & \textbf{37.22} & \textbf{45.06} & \textbf{25.91} & \textbf{23.19} \\
    LLaVA-MR$^\dagger$~\cite{lu2024llavamr} & 2{,}304 (50\%) & 45.49 & 26.52 & 36.01 & 43.86 & 25.00 & 22.38 \\
    \textbf{QUOTE (ours)} & 2{,}304 (50\%) 
        & 45.25 & 26.19 & 35.72 & 43.91 & 24.98 & 22.37 \\
    \midrule
    ToMe~\cite{bolya2023tome}               & 288 (6.25\%) & 45.58 & 26.62 & 36.10 & 44.16 & 25.23 & 22.80 \\
    OTT-Vid$^\dagger$~\cite{kang2026ottvid}  & 288 (6.25\%) & 43.45 & 25.79 & 34.62 & 42.55 & 24.38 & 21.92 \\
    \textbf{QUOTE (ours)} & 288 (6.25\%) 
        & \textbf{46.63} & \textbf{27.70} & \textbf{37.16} & \textbf{44.85} & \textbf{25.97} & \textbf{23.67} \\
    \bottomrule
  \end{tabular}}
  \vspace{-2mm}
\end{table}

%%%%%%%%%%%%
%%% Charades with model : qwen2_5_vl
%%%%%%%%%%%%
\begin{table}[t]
  % \caption{Temporal grounding performance on the Charades-STA test split using Qwen2.5-VL at 2 FPS. Ret. denotes the visual-token retention ratio. No compression keeps every visual token and is trained with the same recipe. $^\ddagger$The released three-stage model evaluated with its own protocol (all 3,720 queries, its own resolution and prompt).}
  \caption{Temporal grounding on Charades-STA with Qwen2.5-VL at 2 FPS. Ret. denotes visual-token retention. The uncompressed model and single-stage GroundVTS~\cite{fan2026groundvts} adaptation use our training recipe. $^\ddagger$Released three-stage GroundVTS evaluated under its original protocol ($3{,}720$ queries, resolution, and prompt).}
  \vspace{-2mm}
  \label{tab:charades_result_Qwen2.5-VL}
  \centering
  \resizebox{1.0\linewidth}{!}{
  \begin{tabular}{@{}lrrrrr@{}}
    \toprule
    Method & Ret. & R1@0.5 $\uparrow$ & R1@0.7 $\uparrow$ & R1-avg $\uparrow$ & mIoU $\uparrow$ \\
    \midrule
    No compression        & 100\%  & 67.23 & 46.17 & 56.70 & 57.80 \\
    
    \midrule
    GroundVTS (adapted)    & 6.25\% & 36.98 & 20.53 & 28.75 & 35.29 \\
    \textbf{QUOTE (ours)} & 6.25\% & \textbf{62.82} & \textbf{40.80} & \textbf{51.81} & \textbf{54.60} \\
    \midrule
    GroundVTS (released)$^\ddagger$ & 6.25\% & 37.93 & 19.09 & 28.51 & 36.88 \\
    \bottomrule
  \end{tabular}}
  \vspace{-4mm}
\end{table}

\subsection{Main results}
\label{sec:exp-main}

\noindent
\textbf{Charades-STA.}
\Cref{tab:charades_result} shows that QUOTE's main advantage
becomes more pronounced as the visual-token budget decreases.
At 2,304 tokens, QUOTE and ToMe achieve similar R1-avg
(46.82 vs.\ 46.71).
Reducing the budget eightfold to 288 tokens lowers QUOTE
by 2.64 points, compared with 8.37 for ToMe and 14.27
for OTT-Vid$^\dagger$.
QUOTE therefore better preserves localization accuracy as
the token budget tightens, reaching 44.18 at 6.25\%
retention and exceeding the two baselines by 5.84 and
14.01 points, respectively.
The advantage over ToMe persists across three seeds at this
budget, with mean R1-avg of 44.42 versus 38.09
(supplementary material).
Compression also offers a favorable trade-off relative to
frame subsampling: with 32 frames compressed to 1,152
tokens, QUOTE exceeds the uncompressed 16-frame baseline
by 1.98 points using half as many visual tokens.
At 288 tokens, it remains within 0.69 points of that
baseline using one-eighth as many, supporting denser
sampling via compression under tight LLM budgets.

\Cref{tab:charades_50ret_comparison} broadens the comparison
to eight compressors at a 2,304-token target budget.
QUOTE exceeds AOT$^\dagger$, PruneVid$^\dagger$, and query
top-$K$ selection by 1.71, 4.72, and 9.92 R1-avg
points, respectively.
Query conditioning alone does not explain the ranking,
as both PruneVid$^\dagger$ and query top-$K$ selection
fall below the query-free ToMe baseline.
QuoTA$^\dagger$, which uses an auxiliary scorer's query relevance
only to set per-frame budgets, trails QUOTE by 8.23 points.
Even at this larger budget, all three query-aware baselines
remain below 288-token QUOTE.
QUOTE instead uses relevance to guide aggregation while keeping
tokens outside the initial anchor set available to the
transport stage (\cref{sec:exp-ablation}).

\begin{figure}[t]
  \centering
  % \vspace{-2mm}
  \includegraphics[width=0.47\textwidth]{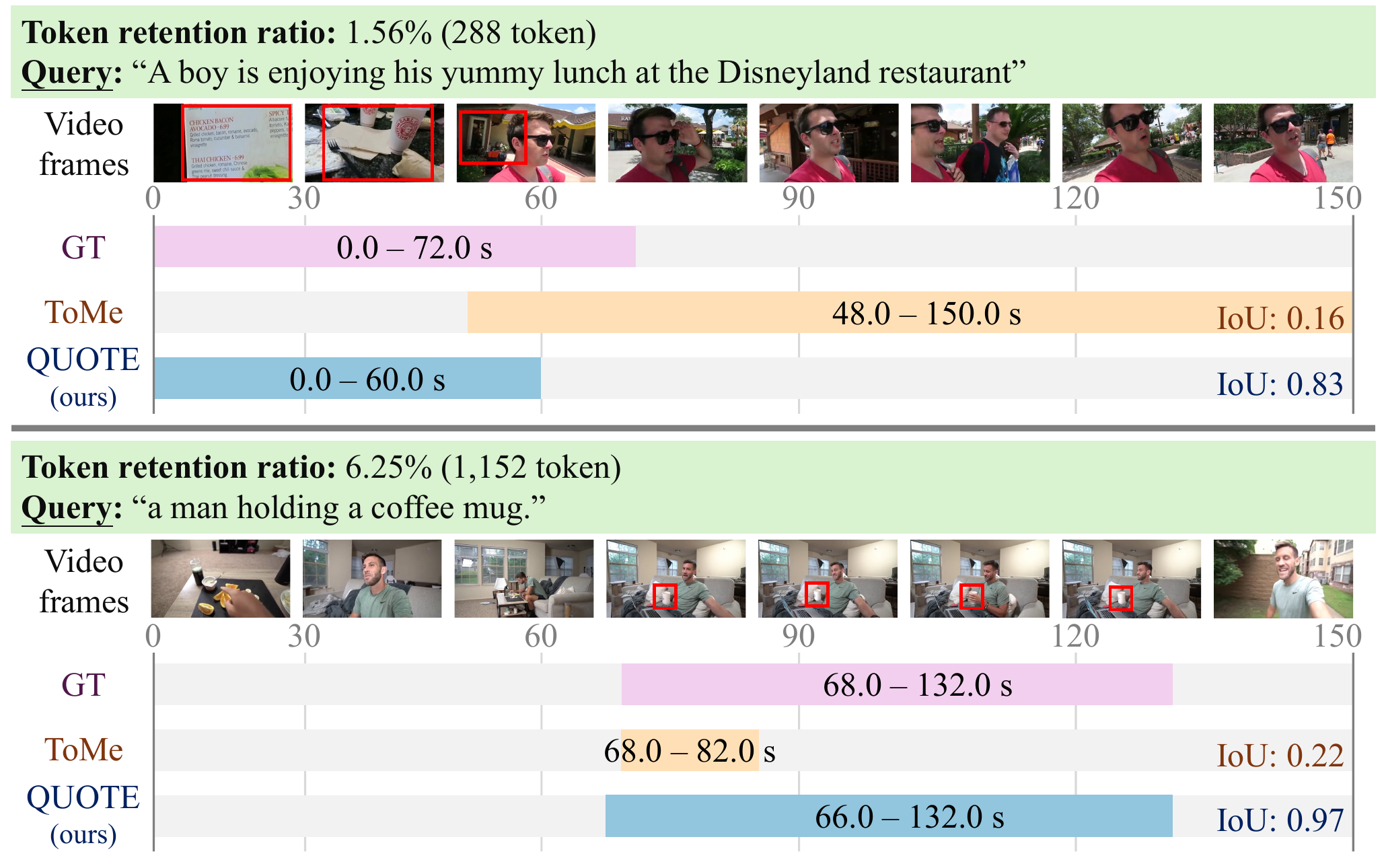}
  % \caption{\red{Qualitative examples on QVHighlights (validation split). Top: $288$ tokens ($1.56\%$ retention),
  % query ``A boy is enjoying his yummy lunch at the Disneyland restaurant''. Bottom: $1{,}152$ tokens ($6.25\%$),
  % query ``a man holding a coffee mug''. Bars show the ground truth and the windows predicted by ToMe and QUOTE,
  % with their IoU. Red boxes mark the content the query refers to; they are drawn for illustration and are not
  % produced by the models.}}
  \caption{Qualitative examples on the QVHighlights validation split at 288 tokens (1.56\% retention, top) and 1,152 tokens (6.25\% retention, bottom). Bars compare ground-truth windows with ToMe and QUOTE predictions and report IoU, with query-relevant regions highlighted in red.}
  \label{fig:qualitative_QVH}
  \vspace{-3mm}
\end{figure}

\noindent
\textbf{QVHighlights.}
\Cref{tab:qvh_result} evaluates compression of 128 sampled
frames (18,432 visual tokens).
At 576 tokens (3.13\% retention), QUOTE improves R1-avg
over ToMe by 3.55 points on validation and 3.93 on test.
The gains extend beyond R1-avg, with test mAP improving
by 3.30 points.
At 288 tokens (1.56\% retention), where extreme compression
lowers overall accuracy, QUOTE still leads ToMe by 1.58
R1-avg points on validation and 1.45 on test, with test gains
concentrated at the stricter overlap threshold
(+2.72 R1@0.7 versus +0.19 R1@0.5).
The support-refinement ablation in \cref{sec:exp-ablation}
examines how adapting the anchors helps when so few output
slots remain.

Both compressors at 576 tokens outperform the uncompressed
16-frame baseline, which uses 2,304 tokens.
QUOTE improves test R1-avg over this baseline by 15.05
points using one-quarter as many visual tokens, supporting
denser frame sampling combined with compression under fixed
budgets. QUOTE's additional gain over ToMe is obtained with
the same frame count and output budget. At a generous
2,304-token budget on validation, ToMe edges out QUOTE by
1.48 points (supplementary material), consistent with
query-free merging remaining competitive when output slots
are plentiful.
\Cref{fig:qualitative_QVH} illustrates both panels:
ToMe predicts a delayed window on the lunch scene at 288 tokens
(IoU 0.16 vs.\ 0.83 for QUOTE) and truncates the coffee-mug interval at
1,152 tokens (0.22 vs.\ 0.97).

\noindent
\textbf{ActivityNet Captions.}
The same budget reduction has a smaller effect on the
query-free baseline in this setting
(\cref{tab:anet_result}).
Reducing the budget from 2,304 to 288 tokens lowers
ToMe by only 1.12 R1-avg points, compared with 8.37
on Charades-STA.
At 2,304 tokens, QUOTE trails ToMe by 1.50 points
(35.72 vs.\ 37.22).
At 288 tokens, it reaches 37.16, exceeding ToMe and
OTT-Vid$^\dagger$ by 1.06 and 2.54 points, respectively.
This is within 0.06 points of the best 2,304-token
result while using one-eighth as many visual tokens.
The smaller gain over ToMe coincides with milder degradation
of query-free merging under compression: when slots are plentiful,
query-seeded anchors and priors concentrate capacity on high-scoring
patches over uniform clip context (\cref{sec:exp-ablation}).

%%%%%%%%%
%%% Charades component ablation
%%%%%%%%%
% \begin{table}[t]
%   \caption{Component ablation on Charades with a 2{,}304-token budget (50\% retention).
%   Parenthesized values indicate absolute gains over Balanced OT.}
%   \label{tab:charades_component_ablation}
%   \centering
%   % \setlength{\tabcolsep}{6pt}
%   \resizebox{1.0\linewidth}{!}{
%   % \begin{tabular}{@{}lrrrrrr@{}}
%   \begin{tabular}{@{}p{2.22cm}rrrrrr@{}}
%     \toprule
%     Method & Tokens & Ret. & R1@0.5 $\uparrow$ & R1@0.7 $\uparrow$ & R1-avg $\uparrow$ & mIoU $\uparrow$ \\
%     \midrule
%     Balanced OT & 2{,}304 & 50\% & 57.08 & 33.96 & 45.52 & 50.12 \\
%     UOT w/o query & 2{,}304 & 50\% & 57.39 (+0.31) & 34.24 (+0.28) & 45.82 (+0.30) & 50.67 (+0.55) \\
%     % \parbox[c]{2.2cm}{\textbf{QUOTE}} & 2{,}304 & 50\% & \parbox[c]{1.7cm}{\textbf{58.27} (+1.19)} & \parbox[c]{0.8cm}{\textbf{35.37} (+1.41)} & \parbox[c]{0.8cm}
%     % {\textbf{46.82} (+1.30)} & \parbox[c]{0.8cm}{\textbf{51.43} (+1.31)} \\[10pt]
%     \textbf{QUOTE (ours)}
%     & 2{,}304 & 50\%
%     & \textbf{58.27} (+1.19)
%     & \textbf{35.37} (+1.41)
%     & \textbf{46.82} (+1.30)
%     & \textbf{51.43} (+1.31) \\
%     \bottomrule
%   \end{tabular}
%   }
% \end{table}

%%%%%%%%%
%%% Charades 主结果 with model : llava-onevision-qwen2-7b-ov
%%%%%%%%%
\begin{table}[t]
  % \caption{Temporal grounding performance on Charades using LLaVA-OneVision (32 frames, 6{,}272 input tokens)
  % under a 392-token budget (6.25\% retention), with the uncompressed 32- and 16-frame models for reference.
  % $^\dagger$Re-implemented in our setting (\cref{sec:exp-baselines}).}
  \caption{Temporal grounding on Charades-STA with LLaVA-OneVision, compressing 32 frames (6,272 tokens) to 392 tokens alongside uncompressed 16- and 32-frame references. ``w/o query'' removes query conditioning from anchors and source priors. $^\dagger$Adapted to our setting (\cref{sec:exp-baselines}).
  }
  \vspace{-2mm}
  \label{tab:charades_onevision_result}
  \centering
  \resizebox{1.0\linewidth}{!}{
  \begin{tabular}{@{}lrrrrrr@{}}
    \toprule
    Method & Tokens & Ret. & R1@0.5 $\uparrow$ 
    & R1@0.7 $\uparrow$ & R1-avg $\uparrow$ & mIoU $\uparrow$ \\
    \midrule
    No compression, 32f & 6{,}272 & 100\% & 66.16 & 42.61 & 54.38 & 57.02 \\
    No compression, 16f & 3{,}136 & -- & 62.99 & 39.16 & 51.07 & 54.49 \\
    \midrule
    OTT-Vid$^\dagger$~\cite{kang2026ottvid} & 392 & 6.25\% & 49.05 & 26.89 & 37.97 & 44.80 \\
    ToMe~\cite{bolya2023tome} & 392 & 6.25\% & 61.69 & 37.66 & 49.67 & 53.40 \\
    QUOTE w/o query & 392 & 6.25\% & 59.26 & 35.31 & 47.29 & 51.69 \\
    \textbf{QUOTE (ours)} & 392 & 6.25\% & \textbf{62.71} & \textbf{39.24} & \textbf{50.98} & \textbf{54.22} \\
    \bottomrule
  \end{tabular}}
  \vspace{-2mm}
\end{table}

\begin{table}[t]
  \caption{Component ablation on Charades-STA with LLaVA-NeXT-Video at 2,304 and 288 tokens. Parentheses show changes relative to QUOTE. ``w/o query'' removes query conditioning from anchors and source priors, while ``QUOTE w/ balanced OT'' keeps query conditioning with exact marginals.}
  \vspace{-2mm}
  \label{tab:charades_component_ablation}
  \label{tab:charades_component_ablation_288}
  \centering
  \newcommand{\da}[1]{{\footnotesize($-#1$)}}
  \setlength{\tabcolsep}{2.5pt}
  \resizebox{\linewidth}{!}{%
  \begin{tabular}{@{}l r@{\,}l r@{\,}l r@{\,}l r@{\,}l@{}}
    \toprule
    Method & \multicolumn{2}{c}{R1@0.5 $\uparrow$} & \multicolumn{2}{c}{R1@0.7 $\uparrow$} & \multicolumn{2}{c}{R1-avg $\uparrow$} & \multicolumn{2}{c@{}}{mIoU $\uparrow$} \\
    \midrule
    \multicolumn{9}{@{}l@{}}{\textit{2,304 tokens (50\% retention)}} \\
    Balanced OT w/o query & 57.08 & \da{1.19} & 33.96 & \da{1.41} & 45.52 & \da{1.30} & 50.12 & \da{1.31} \\
    QUOTE w/o query & 57.39 & \da{0.88} & 34.24 & \da{1.13} & 45.82 & \da{1.00} & 50.67 & \da{0.76} \\
    \textbf{QUOTE (ours)} & \textbf{58.27} & & \textbf{35.37} & & \textbf{46.82} & & \textbf{51.43} & \\
    \midrule
    \multicolumn{9}{@{}l@{}}{\textit{288 tokens (6.25\% retention)}} \\
    QUOTE w/ balanced OT & 49.96 & \da{6.47} & 28.27 & \da{3.65} & 39.12 & \da{5.06} & 45.86 & \da{3.79} \\
    QUOTE w/o query & 50.64 & \da{5.79} & 27.68 & \da{4.24} & 39.16 & \da{5.02} & 45.53 & \da{4.12} \\
    \textbf{QUOTE (ours)} & \textbf{56.43} & & \textbf{31.92} & & \textbf{44.18} & & \textbf{49.65} & \\
    \bottomrule
  \end{tabular}}
  \vspace{-3mm}
\end{table}

\begin{table*}[t]
  % \caption{Inference cost on Charades with LLaVA-NeXT-Video ($F{=}32$; $K{=}288$, or all $4{,}608$ tokens
  %   without compression): single A100-80GB, batch size 1, greedy decoding, median over 100 test queries after
  %   5 warm-up queries, averaged over two passes in opposite method order. TTFT is the time to first token; it
  %   includes the vision encoder and projector ($785$\,ms in every row). Generate is the full response time.
  %   QUOTE uses the batched transport solver described in the supplementary material; OTT-Vid$^\dagger$ runs
  %   its per-clip reference implementation. $^\dagger$Re-implemented in our setting (\cref{sec:exp-baselines}).}
  \caption{Inference latency and peak GPU memory on Charades-STA with LLaVA-NeXT-Video (32 frames), measured on 100 test queries at batch size 1 on one A100 GPU. TTFT denotes time to first token, with speedups over uncompressed inference (4,608 visual tokens). QUOTE uses a batched solver, while OTT-Vid$^\dagger$ uses a per-clip implementation. $^\dagger$Adapted to our setting (\cref{sec:exp-baselines}).} 
  \vspace{-2mm}
  \label{tab:efficiency}
  \centering
  \small
    \resizebox{1.0\linewidth}{!}{
  \begin{tabular}{@{}lrrrrrrrr@{}}
    \toprule
    Method & Visual tokens & Compress (ms) & LLM prefill (ms) & TTFT (ms) & TTFT speedup & Generate (ms) & Generate speedup & Peak mem. (GiB) \\
    \midrule
    No compression & 4{,}608 & -- & 370 & 1{,}160 & 1.00$\times$ & 1{,}510 & 1.00$\times$ & 19.26 \\
    \midrule
    ToMe~\cite{bolya2023tome} & 288 & 34 & 49 & 872 & 1.33$\times$ & 1{,}218 & 1.24$\times$ & 17.12 \\
    OTT-Vid$^\dagger$~\cite{kang2026ottvid} & 288 & 278 & 49 & 1{,}117 & 1.04$\times$ & 1{,}465 & 1.03$\times$ & 17.12 \\
    \textbf{QUOTE (ours)} & 288 & \textbf{17} & 49 & \textbf{857} & \textbf{1.35$\times$} & \textbf{1{,}204} & \textbf{1.25$\times$} & 17.12 \\
    \bottomrule
  \end{tabular}}
  \vspace{-4mm}
    % \begin{tabular}{@{}lrrrrrr@{}}
    %   \toprule
    %   Method & Visual tokens & Compress (ms) & LLM prefill (ms)
    %   & TTFT (ms, speedup) & Generate (ms, speedup) & Peak mem. (GiB) \\
    %   \midrule
    %   No compression & 4{,}608 & -- & 370 & 1{,}160 ($1.00\times$) & 1{,}510 ($1.00\times$) & 19.26 \\
    %   \midrule
    %   ToMe & 288 & 34 & 49 & 872 ($1.33\times$) & 1{,}218 ($1.24\times$) & 17.12 \\
    %   OTT-Vid$^\dagger$ & 288 & 278 & 49 & 1{,}117 ($1.04\times$) & 1{,}465 ($1.03\times$) & 17.12 \\
    %   \textbf{QUOTE (ours)} & 288 & 17 & 49 & \textbf{857} ($\mathbf{1.35\times}$)
    %   & \textbf{1{,}204} ($\mathbf{1.25\times}$) & 17.12 \\
    %   \bottomrule
    % \end{tabular}}
\end{table*}

\noindent
\textbf{Other backbones.}
On Charades-STA, LLaVA-OneVision~\cite{li2024llavaonevision} fits the full 32-frame input within its context
window (\cref{tab:charades_onevision_result}).
At 392 tokens (6.25\% retention), QUOTE reaches
50.98 R1-avg, exceeding ToMe and OTT-Vid$^\dagger$
by 1.31 and 13.01 points, respectively.
Compression costs 3.40 points relative to the uncompressed
32-frame model (54.38), while nearly matching the
16-frame model (51.07) with one-eighth as many visual
tokens.
This provides a favorable accuracy--token trade-off even
when the full input fits within the backbone's context.

Qwen2.5-VL~\cite{bai2025qwen25vl} extends the evaluation to variable-length inputs
sampled at 2\,FPS and a learned query-conditioned
selector (\cref{tab:charades_result_Qwen2.5-VL}).
At 6.25\% target retention, QUOTE reaches 51.81
R1-avg, compared with 28.75 for the single-stage GroundVTS adaptation
under the same fine-tuning recipe.
Relative to the uncompressed model (56.70), the respective
losses are 4.89 and 27.95 points.
QUOTE thus retains substantially more of the uncompressed
model's localization performance at this budget.
Together with the fixed-budget comparison on
LLaVA-NeXT-Video, this result supports combining query
guidance with aggregation across different backbones.
The released three-stage GroundVTS model scores 28.51
under its original protocol and is reported as a separate
reference.

\noindent
\textbf{Compression versus frame subsampling.}
Across Charades-STA, QVHighlights, and LLaVA-OneVision, compressing more
frames exceeds or nearly matches uncompressed 16-frame inputs with the
same or fewer visual tokens. At an equal budget of 2,304 tokens on
Charades-STA, the gain is 1.95 R1-avg points (\cref{tab:charades_result}).
\Cref{sec:exp-efficiency} measures latency and memory at a fixed frame count.

% 组件贡献 → 查询作用与预算 → support refinement
\subsection{Ablation and analysis}
\label{sec:exp-ablation}

\noindent
\textbf{Components.}
\Cref{tab:charades_component_ablation} evaluates UOT and query
conditioning on Charades-STA at 2,304 and 288 tokens.
At 2,304 tokens, relaxing uniform balanced transport adds 0.30 R1-avg
and 0.55 mIoU, while query-conditioned anchors and priors add 1.00
R1-avg, 1.13 R1@0.7, and 0.76 mIoU.
At 288 tokens, both components become critical: removing query
conditioning (QUOTE w/o query) lowers R1-avg from 44.18 to 39.16
($-5.02$) and mIoU from 49.65 to 45.53 ($-4.12$), while enforcing exact
marginals with query conditioning (QUOTE w/ balanced OT) lowers R1-avg
to 39.12 ($-5.06$) and mIoU to 45.86 ($-3.79$), negating the R1-avg gain
from query conditioning.
Forcing poorly matched tokens to transport full prior mass dilutes
scarce query-anchored slots.
Relaxing marginals instead lets off-query patches shed mass, unlike
balanced transport with fixed marginals~\cite{yin2026aviot}.

\noindent
\textbf{Query guidance and budget pressure.}
The query ablation retains query use only in the clip allocator,
which is nearly uniform in our runs, so it mainly measures
token-level query use rather than per-frame budgeting~\cite{luo2026quota}.
On Charades-STA, the ablation costs 1.00 R1-avg at 2,304
tokens vs.\ 5.02 at 288 tokens (5.54 and 5.70 in two additional
seeds), leaving the ablated model within 1.2 points of ToMe.
On LLaVA-OneVision at 392 tokens, it costs 3.69 points
(\cref{tab:charades_onevision_result}).
With refinement disabled, query gains across eight settings
correlate positively with \emph{budget pressure}, defined as
ToMe's R1-avg drop from its best budget (Pearson $r=0.76$,
see the supplementary material).
% \noindent
% \textbf{Query guidance and budget pressure.}
% The query ablation removes query conditioning from the anchors
% and source priors while retaining the query-dependent clip
% allocator.
% On Charades-STA, this costs $1.00$ R1-avg at $2{,}304$ tokens,
% versus $5.54$ and $5.70$ at $288$ tokens in two additional
% seeds (supplementary material). The query ablation removes query conditioning from the anchors
% and source priors while retaining the query-dependent clip
% allocator.
% Because this allocator was nearly uniform in our runs
% (supplementary material), the ablation mainly measures the
% token-level use of the query rather than query-based budget allocation. This differs from frame-budget methods such as
% QuoTA~\cite{luo2026quota}, which use the query only to set
% per-frame budgets and reduce each frame without it.
% At $288$ tokens, the ablated variant remains within $1.2$
% points of ToMe, eliminating most of QUOTE's advantage
% in these runs.
% On LLaVA-OneVision, the loss is $3.69$ points at $6.25\%$
% retention (\cref{tab:charades_onevision_result}).
% An exploratory analysis with refinement disabled in both variants
% finds a positive association between query gains and
% \emph{budget pressure}, defined as ToMe's R1-avg loss relative
% to its best tested budget on each dataset
% (Pearson $r=0.76$ across eight settings; supplementary material).
% This descriptive association does not establish causality.

\begin{figure}[t]
  \centering
  \includegraphics[width=0.95\linewidth]{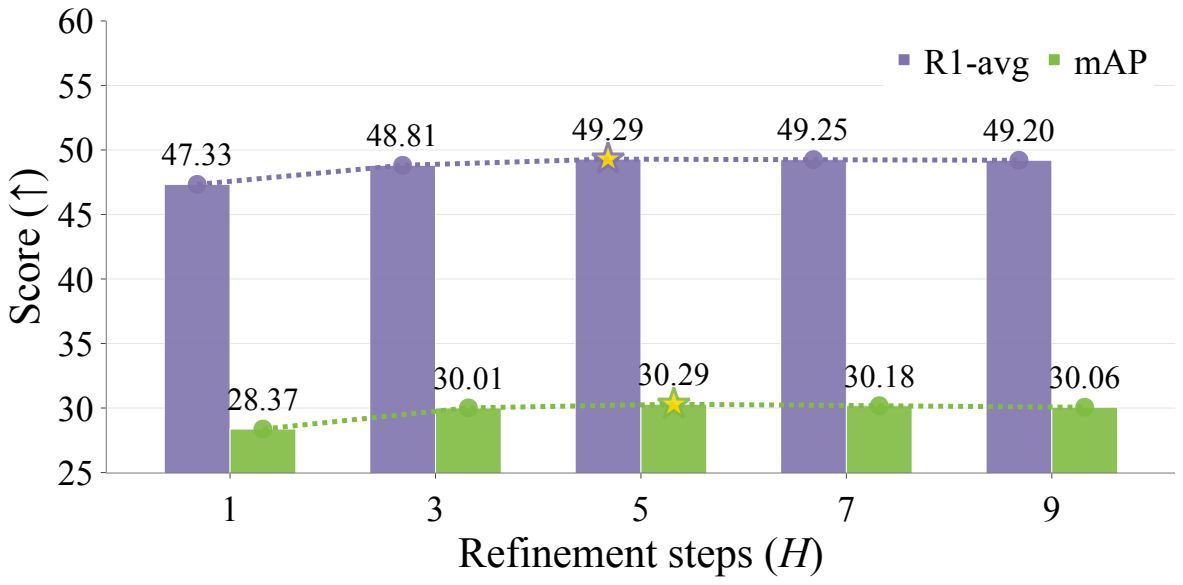}
%   \caption{Effect of the number of support refinement steps $H$ on QVHighlights validation with $288$ visual tokens ($1.56\%$ retention). Yellow stars mark the highest R1-avg and mAP among the evaluated settings, both achieved at $H=5$.}
  \vspace{-2mm}
  \caption{Support refinement steps $H$ on QVHighlights
  validation at 288 tokens (1.56\% retention), with other components fixed.
  Both R1-avg and mAP peak at $H=5$ (yellow stars).}
  \vspace{-4mm}
  \label{fig:qvh_iteration_ablation}
\end{figure}

\noindent
\textbf{Support refinement.}
\Cref{fig:qvh_iteration_ablation} evaluates the refinement
depth on QVHighlights validation at 288 tokens
(4.5 slots per clip on average), with the training recipe
and other components fixed.
Without refinement ($H=0$, not shown), R1-avg is 45.10, below ToMe
(47.71 in \cref{tab:qvh_result}).
Three steps raise it to 48.81 and five achieve the highest
R1-avg (49.29) and mAP (30.29), after which R1-avg plateaus.
Adapting query-selected anchors to clip features is therefore
important under scarce output slots.

\subsection{Efficiency}
\label{sec:exp-efficiency}

\Cref{tab:efficiency} compares inference latency and peak GPU
memory on Charades-STA with LLaVA-NeXT-Video, using 32
frames and either 288 compressed or 4,608 uncompressed
visual tokens. The uncompressed visual input alone exceeds the
backbone's stated 4,096-token context.
Each method runs its selected checkpoint on the same 100
test queries with greedy decoding on one A100 GPU
(80\,GB) at batch size 1.
We average the per-pass medians from two passes with
reversed method order.

All evaluated compressors reduce LLM prefill from 370 to
49\,ms (about $7.5\times$) and peak GPU memory by 11\%.
QUOTE achieves the lowest measured time to first token
(TTFT), reducing it from 1,160 to 857\,ms ($1.35\times$).
The smaller end-to-end gain reflects the 785\,ms spent
in the vision encoder and projector, whose computation is
unaffected by compression.
QUOTE adds 17\,ms of compression overhead, compared with
34\,ms for ToMe and 278\,ms for our per-clip
OTT-Vid$^\dagger$ implementation, which offsets most of
the prefill savings.

Our inference implementation batches independent per-clip
computations and reuses their transport cost matrices.
Compared with the per-clip fused implementation, it reduces
total compression latency from 310 to 17\,ms
(supplementary material).
Training and the reported accuracy results use the fused kernel,
which avoids storing per-update cost matrices during autograd,
while inference needs no backward pass and uses the batched
solver here. With the same checkpoint, switching to the batched
solver changes R1-avg by $-0.11$ points on the full
Charades-STA test split.

\section{Conclusion}
\label{sec:conclusion}
% We presented QUOTE, a visual-token compressor for video temporal grounding
% under an explicit budget, without adding trainable parameters.
% It combines query-conditioned anchors and source priors, support refinement,
% and KL-unbalanced transport, aggregating all sources while allowing poorly
% matched tokens to transport less than their prior mass.
% QUOTE outperforms ToMe at the smallest tested budget on three benchmarks
% with LLaVA-NeXT-Video. Charades-STA experiments cover two further
% backbones; on Qwen2.5-VL, QUOTE outperforms a single-stage GroundVTS
% adaptation under the same fine-tuning recipe.
% Ablations support query-conditioned anchors and source priors in several
% settings, and refinement on QVHighlights at 288 tokens.
% These results support compressing denser temporal samples under limited
% visual-token budgets, with measured latency and memory savings at a fixed
% frame count.
We presented QUOTE, a parameter-free visual-token compressor integrated
during grounding fine-tuning under an explicit token budget.
Query similarity initializes anchors and source mass priors,
support refinement adapts the anchors to clip content, and
KL-unbalanced transport aggregates all source tokens while
allowing poorly matched tokens to transport less than their
prior mass.
Across three benchmarks on LLaVA-NeXT-Video, QUOTE consistently outperforms ToMe under tight visual-token budgets.
Additional experiments on Charades-STA with LLaVA-OneVision and Qwen2.5-VL further support its generality, including gains over a single-stage GroundVTS adaptation under the same fine-tuning recipe.
% Our ablations show gains from query-conditioned anchors and source
% priors in several evaluated settings and from refinement on QVHighlights
% at 288 tokens.
Overall, our results support compressing denser temporal samples
to improve localization under a limited visual-token budget,
with measured latency and memory savings at a fixed
frame count.
{
    \small
    \bibliographystyle{ieeenat_fullname}
    \bibliography{main}

@String(IJCV  = {IJCV})

@String(CVPR  = {CVPR})

@String(ICCV  = {ICCV})

@String(ECCV  = {ECCV})

@String(ICPR  = {ICPR})

@String(ICLR  = {ICLR})

@String(AAAI  = {AAAI})

@inproceedings{cuturi2013sinkhorn,
    title     = {{Sinkhorn Distances: Lightspeed Computation of Optimal Transport}},
    author    = {Marco Cuturi},
    booktitle = {NeurIPS},
    pages     = {2292--2300},
    year      = {2013}
}

@inproceedings{ye2026flashsinkhorn,
    title     = {{FlashSinkhorn: IO-Aware Entropic Optimal Transport on GPU}},
    author    = {Felix X.-F. Ye and Xingjie Li and An Yu and Ming-Ching Chang and Linsong Chu and Davis Wertheimer},
    booktitle = {ICML},
    pages     = {148450--148485},
    year      = {2026}
}

@article{chizat2018scaling,
    title   = {{Scaling Algorithms for Unbalanced Optimal Transport Problems}},
    author  = {L{\'e}na{\"\i}c Chizat and Gabriel Peyr{\'e} and Bernhard Schmitzer and Fran{\c{c}}ois-Xavier Vialard},
    journal = {Mathematics of Computation},
    volume  = {87},
    number  = {314},
    pages   = {2563--2609},
    year    = {2018}
}

@article{sejourne2019sinkhorn,
    title   = {{Sinkhorn Divergences for Unbalanced Optimal Transport}},
    author  = {Thibault S{\'e}journ{\'e} and Jean Feydy and Fran{\c{c}}ois-Xavier Vialard and Alain Trouv{\'e} and Gabriel Peyr{\'e}},
    journal = {arXiv preprint arXiv:1910.12958},
    year    = {2019}
}

@article{peyre2019computational,
    title   = {{Computational Optimal Transport}},
    author  = {Gabriel Peyr{\'e} and Marco Cuturi},
    journal = {Foundations and Trends in Machine Learning},
    volume  = {11},
    number  = {5--6},
    pages   = {355--607},
    year    = {2019}
}

@inproceedings{deplaen2023uot,
    title     = {{Unbalanced Optimal Transport: A Unified Framework for Object Detection}},
    author    = {De Plaen, Henri and De Plaen, Pierre-Fran{\c{c}}ois and Suykens, Johan A. K. and Proesmans, Marc and Tuytelaars, Tinne and Van Gool, Luc},
    booktitle = {CVPR},
    pages     = {3198--3207},
    year      = {2023}
}

@inproceedings{fatras2021unbalanced,
    title     = {{Unbalanced Minibatch Optimal Transport; Applications to Domain Adaptation}},
    author    = {Kilian Fatras and Thibault S{\'e}journ{\'e} and R{\'e}mi Flamary and Nicolas Courty},
    booktitle = {ICML},
    pages     = {3186--3197},
    year      = {2021}
}

@article{liero2018optimal,
    title   = {{Optimal Entropy-Transport Problems and a New Hellinger--Kantorovich Distance Between Positive Measures}},
    author  = {Matthias Liero and Alexander Mielke and Giuseppe Savar{\'e}},
    journal = {Inventiones Mathematicae},
    volume  = {211},
    number  = {3},
    pages   = {969--1117},
    year    = {2018}
}

@article{benamou2015iterative,
    title   = {{Iterative Bregman Projections for Regularized Transportation Problems}},
    author  = {Jean-David Benamou and Guillaume Carlier and Marco Cuturi and Luca Nenna and Gabriel Peyr{\'e}},
    journal = {SIAM Journal on Scientific Computing},
    volume  = {37},
    number  = {2},
    pages   = {A1111--A1138},
    year    = {2015}
}

@inproceedings{li2026holmes,
    title     = {{Revisiting Uncertainty: On Evidential Learning for Partially Relevant Video Retrieval}},
    author    = {Jun Li and Peifeng Lai and Xuhang Lou and Jinpeng Wang and Yuting Wang and Ke Chen and Yaowei Wang and Shu-Tao Xia},
    booktitle = {ICML},
    pages     = {67795--67810},
    year      = {2026}
}

@inproceedings{liu2023llava,
    title     = {{Visual Instruction Tuning}},
    author    = {Haotian Liu and Chunyuan Li and Qingyang Wu and Yong Jae Lee},
    booktitle = {NeurIPS},
    pages     = {34892--34916},
    year      = {2023}
}

@misc{zhang2024llavanextvideo,
    title        = {{LLaVA-NeXT: A Strong Zero-shot Video Understanding Model}},
    author       = {Yuanhan Zhang and Bo Li and Haotian Liu and Yong Jae Lee and Liangke Gui and Di Fu and Jiashi Feng and Ziwei Liu and Chunyuan Li},
    howpublished = {\url{https://llava-vl.github.io/blog/2024-04-30-llava-next-video/}},
    year         = {2024}
}

@article{li2024llavaonevision,
    title   = {{LLaVA-OneVision: Easy Visual Task Transfer}},
    author  = {Bo Li and Yuanhan Zhang and Dong Guo and Renrui Zhang and Feng Li and Hao Zhang and Kaichen Zhang and Peiyuan Zhang and Yanwei Li and Ziwei Liu and Chunyuan Li},
    journal = {Transactions on Machine Learning Research},
    year    = {2025}
}

@article{bai2025qwen25vl,
    title   = {{Qwen2.5-VL Technical Report}},
    author  = {Shuai Bai and Keqin Chen and Xuejing Liu and Jialin Wang and Wenbin Ge and Sibo Song and Kai Dang and Peng Wang and Shijie Wang and Jun Tang and Humen Zhong and Yuanzhi Zhu and Mingkun Yang and Zhaohai Li and Jianqiang Wan and Pengfei Wang and Wei Ding and Zheren Fu and Yiheng Xu and Jiabo Ye and Xi Zhang and Tianbao Xie and Zesen Cheng and Hang Zhang and Zhibo Yang and Haiyang Xu and Junyang Lin},
    journal = {arXiv preprint arXiv:2502.13923},
    year    = {2025}
}

@inproceedings{li2023blip2,
    title     = {{BLIP-2: Bootstrapping Language-Image Pre-training with Frozen Image Encoders and Large Language Models}},
    author    = {Junnan Li and Dongxu Li and Silvio Savarese and Steven Hoi},
    booktitle = {ICML},
    pages     = {19730--19742},
    year      = {2023}
}

@inproceedings{alayrac2022flamingo,
    title     = {{Flamingo: A Visual Language Model for Few-Shot Learning}},
    author    = {Jean-Baptiste Alayrac and Jeff Donahue and Pauline Luc and Antoine Miech and Iain Barr and Yana Hasson and Karel Lenc and Arthur Mensch and Katherine Millican and Malcolm Reynolds and Roman Ring and Eliza Rutherford and Serkan Cabi and Tengda Han and Zhitao Gong and Sina Samangooei and Marianne Monteiro and Jacob Menick and Sebastian Borgeaud and Andrew Brock and Aida Nematzadeh and Sahand Sharifzadeh and Miko{\l}aj Bi{\'n}kowski and Ricardo Barreira and Oriol Vinyals and Andrew Zisserman and Kar{\'e}n Simonyan},
    booktitle = {NeurIPS},
    pages     = {23716--23736},
    year      = {2022}
}

@inproceedings{bolya2023tome,
    title     = {{Token Merging: Your ViT But Faster}},
    author    = {Daniel Bolya and Cheng-Yang Fu and Xiaoliang Dai and Peizhao Zhang and Christoph Feichtenhofer and Judy Hoffman},
    booktitle = {ICLR},
    year      = {2023}
}

@inproceedings{chen2024fastv,
    title     = {{An Image is Worth 1/2 Tokens After Layer 2: Plug-and-Play Inference Acceleration for Large Vision-Language Models}},
    author    = {Liang Chen and Haozhe Zhao and Tianyu Liu and Shuai Bai and Junyang Lin and Chang Zhou and Baobao Chang},
    booktitle = {ECCV},
    pages     = {19--35},
    year      = {2024}
}

@inproceedings{shang2025prumerge,
    title     = {{LLaVA-PruMerge: Adaptive Token Reduction for Efficient Large Multimodal Models}},
    author    = {Yuzhang Shang and Mu Cai and Bingxin Xu and Yong Jae Lee and Yan Yan},
    booktitle = {ICCV},
    pages     = {22857--22867},
    year      = {2025}
}

@inproceedings{zhang2025sparsevlm,
    title     = {{SparseVLM: Visual Token Sparsification for Efficient Vision-Language Model Inference}},
    author    = {Yuan Zhang and Chun-Kai Fan and Junpeng Ma and Wenzhao Zheng and Tao Huang and Kuan Cheng and Denis A. Gudovskiy and Tomoyuki Okuno and Yohei Nakata and Kurt Keutzer and Shanghang Zhang},
    booktitle = {ICML},
    pages     = {74840--74857},
    year      = {2025}
}

@inproceedings{yang2025visionzip,
    title     = {{VisionZip: Longer is Better but Not Necessary in Vision Language Models}},
    author    = {Senqiao Yang and Yukang Chen and Zhuotao Tian and Chengyao Wang and Jingyao Li and Bei Yu and Jiaya Jia},
    booktitle = {CVPR},
    pages     = {19792--19802},
    year      = {2025}
}

@inproceedings{xing2025pyramiddrop,
    title     = {{Conical Visual Concentration for Efficient Large Vision-Language Models}},
    author    = {Long Xing and Qidong Huang and Xiaoyi Dong and Jiajie Lu and Pan Zhang and Yuhang Zang and Yuhang Cao and Conghui He and Jiaqi Wang and Feng Wu and Dahua Lin},
    booktitle = {CVPR},
    pages     = {14593--14603},
    year      = {2025}
}

@inproceedings{tao2025dycoke,
    title     = {{DyCoke: Dynamic Compression of Tokens for Fast Video Large Language Models}},
    author    = {Keda Tao and Can Qin and Haoxuan You and Yang Sui and Huan Wang},
    booktitle = {CVPR},
    pages     = {18992--19001},
    year      = {2025}
}

@inproceedings{huang2024prunevid,
    title     = {{PruneVid: Visual Token Pruning for Efficient Video Large Language Models}},
    author    = {Xiaohu Huang and Hao Zhou and Kai Han},
    booktitle = {Findings of the Association for Computational Linguistics: ACL},
    pages     = {19959--19973},
    year      = {2025}
}

@inproceedings{shao2025holitom,
    title     = {{HoliTom: Holistic Token Merging for Fast Video Large Language Models}},
    author    = {Kele Shao and Keda Tao and Can Qin and Haoxuan You and Yang Sui and Huan Wang},
    booktitle = {NeurIPS},
    pages     = {135547--135570},
    year      = {2025}
}

@inproceedings{shen2025fastvid,
    title     = {{FastVID: Dynamic Density Pruning for Fast Video Large Language Models}},
    author    = {Leqi Shen and Guoqiang Gong and Tao He and Yifeng Zhang and Pengzhang Liu and Sicheng Zhao and Guiguang Ding},
    booktitle = {NeurIPS},
    pages     = {123553--123581},
    year      = {2025}
}

@inproceedings{li2024llamavid,
    title     = {{LLaMA-VID: An Image is Worth 2 Tokens in Large Language Models}},
    author    = {Yanwei Li and Chengyao Wang and Jiaya Jia},
    booktitle = {ECCV},
    pages     = {323--340},
    year      = {2024}
}

@inproceedings{jin2024chatunivi,
    title     = {{Chat-UniVi: Unified Visual Representation Empowers Large Language Models with Image and Video Understanding}},
    author    = {Peng Jin and Ryuichi Takanobu and Wancai Zhang and Xiaochun Cao and Li Yuan},
    booktitle = {CVPR},
    pages     = {13700--13710},
    year      = {2024}
}

@inproceedings{shu2025videoxl,
    title     = {{Video-XL: Extra-Long Vision Language Model for Hour-Scale Video Understanding}},
    author    = {Yan Shu and Zheng Liu and Peitian Zhang and Minghao Qin and Junjie Zhou and Zhengyang Liang and Tiejun Huang and Bo Zhao},
    booktitle = {CVPR},
    pages     = {26160--26169},
    year      = {2025}
}

@inproceedings{shen2024longvu,
    title     = {{LongVU: Spatiotemporal Adaptive Compression for Long Video-Language Understanding}},
    author    = {Xiaoqian Shen and Yunyang Xiong and Changsheng Zhao and Lemeng Wu and Jun Chen and Chenchen Zhu and Zechun Liu and Fanyi Xiao and Balakrishnan Varadarajan and Florian Bordes and Zhuang Liu and Hu Xu and Hyunwoo J. Kim and Bilge Soran and Raghuraman Krishnamoorthi and Mohamed Elhoseiny and Vikas Chandra},
    booktitle = {ICML},
    pages     = {54582--54599},
    year      = {2025}
}

@article{xu2024slowfastllava,
    title   = {{SlowFast-LLaVA: A Strong Training-Free Baseline for Video Large Language Models}},
    author  = {Mingze Xu and Mingfei Gao and Zhe Gan and Hong-You Chen and Zhengfeng Lai and Haiming Gang and Kai Kang and Afshin Dehghan},
    journal = {arXiv preprint arXiv:2407.15841},
    year    = {2024}
}

@article{li2024tokenpacker,
    title   = {{TokenPacker: Efficient Visual Projector for Multimodal LLM}},
    author  = {Wentong Li and Yuqian Yuan and Jian Liu and Dongqi Tang and Song Wang and Jie Qin and Jianke Zhu and Lei Zhang},
    journal = {IJCV},
    volume  = {133},
    number  = {10},
    pages   = {6794--6812},
    year    = {2025}
}

@inproceedings{ye2024vocollama,
    title     = {{VoCo-LLaMA: Towards Vision Compression with Large Language Models}},
    author    = {Xubing Ye and Yukang Gan and Xiaoke Huang and Yixiao Ge and Yansong Tang},
    booktitle = {CVPR},
    pages     = {29836--29846},
    year      = {2025}
}

@inproceedings{tran2024pitome,
    title     = {{Accelerating Transformers with Spectrum-Preserving Token Merging}},
    author    = {Hoai-Chau Tran and Duy M. H. Nguyen and Duy M. Nguyen and TrungTin Nguyen and Ngan Le and Pengtao Xie and Daniel Sonntag and James Y. Zou and Binh T. Nguyen and Mathias Niepert},
    booktitle = {NeurIPS},
    pages     = {30772--30810},
    year      = {2024}
}

@inproceedings{choi2024vidtldr,
    title     = {{vid-TLDR: Training-Free Token Merging for Light-Weight Video Transformer}},
    author    = {Joonmyung Choi and Sanghyeok Lee and Jaewon Chu and Minhyuk Choi and Hyunwoo J. Kim},
    booktitle = {CVPR},
    pages     = {18771--18781},
    year      = {2024}
}

@inproceedings{lee2024videotokenmerging,
    title     = {{Video Token Merging for Long Video Understanding}},
    author    = {Seon-Ho Lee and Jue Wang and Zhikang Zhang and David Fan and Xinyu Li},
    booktitle = {NeurIPS},
    pages     = {13851--13871},
    year      = {2024}
}

@inproceedings{li2026aot,
    title     = {{Token Reduction via Local and Global Contexts Optimization for Efficient Video Large Language Models}},
    author    = {Jinlong Li and Liyuan Jiang and Haonan Zhang and Nicu Sebe},
    booktitle = {CVPR},
    pages     = {10451--10461},
    year      = {2026}
}

@article{kang2026ottvid,
    title   = {{OTT-Vid: Optimal Transport Temporal Token Compression for Video Large Language Models}},
    author  = {Minseok Kang and Minhyeok Lee and Jungho Lee and Minjung Kim and Donghyeong Kim and Dayeon Lee and Heeseung Choi and {Ig-Jae} Kim and Sangyoun Lee},
    journal = {arXiv preprint arXiv:2605.11803},
    year    = {2026}
}

@article{yin2026aviot,
    title   = {{Aggregating Visual Information with Optimal Transport for VideoLM Token Compression}},
    author  = {Wenti Yin and Xiaotian Han and Junyuan Shang and Yuchen Ding and Shuohuan Wang and Dianhai Yu and Changxin Gao and Nong Sang},
    journal = {arXiv preprint arXiv:2608.20473},
    year    = {2026}
}

@inproceedings{chen2026otprune,
    title     = {{OTPrune: Distribution-Aligned Visual Token Pruning via Optimal Transport}},
    author    = {Xiwen Chen and Wenhui Zhu and Gen Li and Xuanzhao Dong and Yujian Xiong and Hao Wang and Peijie Qiu and Qingquan Song and Zhipeng Wang and Shao Tang and Yalin Wang and Abolfazl Razi},
    booktitle = {CVPR Findings},
    pages     = {5852--5862},
    year      = {2026}
}

@inproceedings{fan2026groundvts,
    title     = {{GroundVTS: Visual Token Sampling in Multimodal Large Language Models for Video Temporal Grounding}},
    author    = {Rong Fan and Kaiyan Xiao and Minghao Zhu and Liuyi Wang and Kai Dai and Zhao Yang},
    booktitle = {CVPR},
    pages     = {10408--10418},
    year      = {2026}
}

@inproceedings{li2026semvid,
    title     = {{Keeping the Evidence Chain: Semantic Evidence Allocation for Training-Free Token Pruning in Video Temporal Grounding}},
    author    = {Jiaqi Li and Shuntian Zheng and Yixian Shen and Jia-Hong Huang and Xiaoman Lu and Minzhe Ni and Yu Guan},
    booktitle = {ECCV},
    pages     = {549--567},
    year      = {2026}
}

@article{li2025qtsplus,
    title   = {{Seeing the Forest and the Trees: Query-Aware Tokenizer for Long-Video Multimodal Language Models}},
    author  = {Siyou Li and Huanan Wu and Juexi Shao and Yinghao Ma and Yujian Gan and Yihao Luo and Yuwei Wang and Dong Nie and Lu Wang and Wenqing Wu and Le Zhang and Massimo Poesio and Juntao Yu},
    journal = {arXiv preprint arXiv:2511.11910},
    year    = {2025}
}

@inproceedings{luo2026quota,
    title     = {{QuoTA: Query-oriented Token Assignment via CoT Query Decouple for Long Video Comprehension}},
    author    = {Yongdong Luo and Wang Chen and Weizhong Huang and Shukang Yin and Haojia Lin and Jinfa Huang and Chaoyou Fu and Jiayi Ji and Xiawu Zheng and Jiebo Luo},
    booktitle = {AAAI},
    pages     = {24160--24168},
    year      = {2026}
}

@inproceedings{zhang2025cdpruner,
    title     = {{Beyond Attention or Similarity: Maximizing Conditional Diversity for Token Pruning in MLLMs}},
    author    = {Qizhe Zhang and Mengzhen Liu and Lichen Li and Ming Lu and Yuan Zhang and Junwen Pan and Qi She and Shanghang Zhang},
    booktitle = {NeurIPS},
    pages     = {25438--25468},
    year      = {2025}
}

@inproceedings{liu2025bolt,
    title     = {{BOLT: Boost Large Vision-Language Model Without Training for Long-form Video Understanding}},
    author    = {Shuming Liu and Chen Zhao and Tianqi Xu and Bernard Ghanem},
    booktitle = {CVPR},
    pages     = {3318--3327},
    year      = {2025}
}

@inproceedings{ren2024timechat,
    title     = {{TimeChat: A Time-sensitive Multimodal Large Language Model for Long Video Understanding}},
    author    = {Shuhuai Ren and Linli Yao and Shicheng Li and Xu Sun and Lu Hou},
    booktitle = {CVPR},
    pages     = {14313--14323},
    year      = {2024}
}

@inproceedings{huang2024vtimellm,
    title     = {{VTimeLLM: Empower LLM to Grasp Video Moments}},
    author    = {Bin Huang and Xin Wang and Hong Chen and Zihan Song and Wenwu Zhu},
    booktitle = {CVPR},
    pages     = {14271--14280},
    year      = {2024}
}

@inproceedings{qian2024momentor,
    title     = {{Momentor: Advancing Video Large Language Model with Fine-Grained Temporal Reasoning}},
    author    = {Long Qian and Juncheng Li and Yu Wu and Yaobo Ye and Hao Fei and Tat-Seng Chua and Yueting Zhuang and Siliang Tang},
    booktitle = {ICML},
    pages     = {41340--41356},
    year      = {2024}
}

@article{wang2024hawkeye,
    title   = {{HawkEye: Training Video-Text LLMs for Grounding Text in Videos}},
    author  = {Yueqian Wang and Xiaojun Meng and Jianxin Liang and Yuxuan Wang and Qun Liu and Dongyan Zhao},
    journal = {arXiv preprint arXiv:2403.10228},
    year    = {2024}
}

@inproceedings{huang2024lita,
    title     = {{LITA: Language Instructed Temporal-Localization Assistant}},
    author    = {De-An Huang and Shijia Liao and Subhashree Radhakrishnan and Hongxu Yin and Pavlo Molchanov and Zhiding Yu and Jan Kautz},
    booktitle = {ECCV},
    pages     = {202--218},
    year      = {2024}
}

@inproceedings{guo2025vtgllm,
    title     = {{VTG-LLM: Integrating Timestamp Knowledge into Video LLMs for Enhanced Video Temporal Grounding}},
    author    = {Yongxin Guo and Jingyu Liu and Mingda Li and Dingxin Cheng and Xiaoying Tang and Dianbo Sui and Qingbin Liu and Xi Chen and Kevin Zhao},
    booktitle = {AAAI},
    pages     = {3302--3310},
    year      = {2025}
}

@inproceedings{rodriguez2024chrono,
    title     = {{Chrono: A Simple Blueprint for Representing Time in MLLMs}},
    author    = {Boris Meinardus and Hector G. Rodriguez and Anil Batra and Anna Rohrbach and Marcus Rohrbach},
    booktitle = {ICCVW},
    pages     = {4151--4156},
    year      = {2025}
}

@inproceedings{guo2025trace,
    title     = {{TRACE: Temporal Grounding Video LLM via Causal Event Modeling}},
    author    = {Yongxin Guo and Jingyu Liu and Mingda Li and Qingbin Liu and Xi Chen and Xiaoying Tang},
    booktitle = {ICLR},
    year      = {2025}
}

@inproceedings{wang2025groundedvideollm,
    title     = {{Grounded-VideoLLM: Sharpening Fine-grained Temporal Grounding in Video Large Language Models}},
    author    = {Haibo Wang and Zhiyang Xu and Yu Cheng and Shizhe Diao and Yufan Zhou and Yixin Cao and Qifan Wang and Weifeng Ge and Lifu Huang},
    booktitle = {Findings of the Association for Computational Linguistics: EMNLP},
    pages     = {959--975},
    year      = {2025}
}

@article{chen2024timemarker,
    title   = {{TimeMarker: A Versatile Video-LLM for Long and Short Video Understanding with Superior Temporal Localization Ability}},
    author  = {Shimin Chen and Xiaohan Lan and Yitian Yuan and Zequn Jie and Lin Ma},
    journal = {arXiv preprint arXiv:2411.18211},
    year    = {2024}
}

@inproceedings{lu2024llavamr,
    title     = {{LLaVA-MR: Large Language-and-Vision Assistant for Video Moment Retrieval}},
    author    = {Weiheng Lu and Jian Li and An Yu and Ming-Ching Chang},
    booktitle = {ICPR},
    pages     = {678--693},
    year      = {2026}
}

@inproceedings{zeng2025timesuite,
    title     = {{TimeSuite: Improving MLLMs for Long Video Understanding via Grounded Tuning}},
    author    = {Xiangyu Zeng and Kunchang Li and Chenting Wang and Xinhao Li and Tianxiang Jiang and Ziang Yan and Songze Li and Yansong Shi and Zhengrong Yue and Yi Wang and Yali Wang and Yu Qiao and Limin Wang},
    booktitle = {ICLR},
    year      = {2025}
}

@inproceedings{wu2025numpro,
    title     = {{Number it: Temporal Grounding Videos like Flipping Manga}},
    author    = {Yongliang Wu and Xinting Hu and Yuyang Sun and Yizhou Zhou and Wenbo Zhu and Fengyun Rao and Bernt Schiele and Xu Yang},
    booktitle = {CVPR},
    pages     = {13754--13765},
    year      = {2025}
}

@inproceedings{wang2025timer1,
    title     = {{Time-R1: Post-Training Large Vision Language Model for Temporal Video Grounding}},
    author    = {Ye Wang and Ziheng Wang and Boshen Xu and Yang Du and Kejun Lin and Zihan Xiao and Zihao Yue and Jianzhong Ju and Liang Zhang and Dingyi Yang and Xiangnan Fang and Zewen He and Zhenbo Luo and Wenxuan Wang and Junqi Lin and Jian Luan and Qin Jin},
    booktitle = {NeurIPS},
    pages     = {83330--83364},
    year      = {2025}
}

@article{li2025videochatr1,
    title   = {{VideoChat-R1: Enhancing Spatio-Temporal Perception via Reinforcement Fine-Tuning}},
    author  = {Xinhao Li and Ziang Yan and Desen Meng and Lu Dong and Xiangyu Zeng and Yinan He and Yali Wang and Yu Qiao and Yi Wang and Limin Wang},
    journal = {arXiv preprint arXiv:2504.06958},
    year    = {2025}
}

@inproceedings{liu2024etbench,
    title     = {{E.T. Bench: Towards Open-Ended Event-Level Video-Language Understanding}},
    author    = {Ye Liu and Zongyang Ma and Zhongang Qi and Yang Wu and Ying Shan and Chang Wen Chen},
    booktitle = {NeurIPS},
    pages     = {32076--32110},
    year      = {2024}
}

@inproceedings{gao2017tall,
    title     = {{TALL: Temporal Activity Localization via Language Query}},
    author    = {Jiyang Gao and Chen Sun and Zhenheng Yang and Ram Nevatia},
    booktitle = {ICCV},
    pages     = {5277--5285},
    year      = {2017}
}

@inproceedings{krishna2017dense,
    title     = {{Dense-Captioning Events in Videos}},
    author    = {Ranjay Krishna and Kenji Hata and Frederic Ren and Li Fei-Fei and Juan Carlos Niebles},
    booktitle = {ICCV},
    pages     = {706--715},
    year      = {2017}
}

@inproceedings{lei2021qvhighlights,
    title     = {{Detecting Moments and Highlights in Videos via Natural Language Queries}},
    author    = {Jie Lei and Tamara L. Berg and Mohit Bansal},
    booktitle = {NeurIPS},
    pages     = {11846--11858},
    year      = {2021}
}

@inproceedings{zhang2020learning,
    title     = {{Learning 2D Temporal Adjacent Networks for Moment Localization with Natural Language}},
    author    = {Songyang Zhang and Houwen Peng and Jianlong Fu and Jiebo Luo},
    booktitle = {AAAI},
    pages     = {12870--12877},
    year      = {2020}
}

@inproceedings{moon2023qddetr,
    title     = {{Query-Dependent Video Representation for Moment Retrieval and Highlight Detection}},
    author    = {WonJun Moon and Sangeek Hyun and SangUk Park and Dongchan Park and Jae-Pil Heo},
    booktitle = {CVPR},
    pages     = {23023--23033},
    year      = {2023}
}

@inproceedings{lin2023univtg,
    title     = {{UniVTG: Towards Unified Video-Language Temporal Grounding}},
    author    = {Kevin Qinghong Lin and Pengchuan Zhang and Joya Chen and Shraman Pramanick and Difei Gao and Alex Jinpeng Wang and Rui Yan and Mike Zheng Shou},
    booktitle = {ICCV},
    pages     = {2782--2792},
    year      = {2023}
}

@inproceedings{liu2022umt,
    title     = {{UMT: Unified Multi-modal Transformers for Joint Video Moment Retrieval and Highlight Detection}},
    author    = {Ye Liu and Siyuan Li and Yang Wu and Chang Wen Chen and Ying Shan and Xiaohu Qie},
    booktitle = {CVPR},
    pages     = {3032--3041},
    year      = {2022}
}

@article{moon2023cgdetr,
    title   = {{Correlation-Guided Query-Dependency Calibration for Video Temporal Grounding}},
    author  = {WonJun Moon and Sangeek Hyun and SuBeen Lee and Jae-Pil Heo},
    journal = {arXiv preprint arXiv:2311.08835},
    year    = {2023}
}

@inproceedings{liu2024r2tuning,
    title     = {{R$^2$-Tuning: Efficient Image-to-Video Transfer Learning for Video Temporal Grounding}},
    author    = {Ye Liu and Jixuan He and Wanhua Li and Junsik Kim and Donglai Wei and Hanspeter Pfister and Chang Wen Chen},
    booktitle = {ECCV},
    pages     = {421--438},
    year      = {2024}
}
}


\end{document}